%% file: sample.tex
\documentclass[twoside,11pt]{article}

\usepackage{blindtext}

\usepackage[preprint]{jmlr2e}

\usepackage{hyperref}
\usepackage{url}
\usepackage{algorithm}%
\usepackage{algorithmicx}%
\usepackage{algpseudocode}%
\usepackage{listings}%
\usepackage{graphicx}
\usepackage{amsmath}
\usepackage{float}

\usepackage[inline]{enumitem}
\usepackage{pgf}
\usepackage{array}
\usepackage{subcaption}

\usepackage{tikz}
\usetikzlibrary {shapes.geometric}
\usetikzlibrary{calc, positioning}
\usepackage[dvipsnames]{xcolor}
\usepackage{layouts}

\usepackage{multirow}
\usepackage{booktabs}

\usepackage{lastpage}
\jmlrheading{27}{2026}{1-\pageref{LastPage}}{8/26; }{}{21-0000}{Thaki, Mahmud, Rahman and Khan}

\ShortHeadings{Addressing Node Integration Skewness in Graph Neural Networks}{Thaki, Mahmud, Rahman and Khan}
\firstpageno{1}

\begin{document}

\title{HGAT: Addressing Node Integration Skewness in Graph Neural Networks Using Hop-Wise Attention}

\author{\name Abdullah Al Thaki \email abdullahal-2016914403@cs.du.ac.bd \\
       \addr Department of Computer Science and Engineering\\
       University of Dhaka \\
       \addr Department of Computer Science and Engineering \\
       Shahjalal University of Science and Technology\AND
       \name Syed Mumtahin Mahmud \email syedmumtahin-2019617833@cs.du.ac.bd \\
       \addr Department of Computer Science and Engineering\\
       University of Dhaka
       \AND
       \name Md Mahmudur Rahman \email mahmudur@du.ac.bd \\
       \addr Department of Computer Science and Engineering\\
       University of Dhaka
       \AND
       \name Md. Mosaddek Khan \email mosaddek@du.ac.bd\\
       \addr Department of Computer Science and Engineering\\
       University of Dhaka}

\editor{}

\maketitle

\begin{abstract}%   <- trailing '%' for backward compatibility of .sty file
Graph neural networks (GNNs) often suffer performance degradation as their layer count grows, typically due to the well-known problems of over-smoothing and over-squashing. In this work, we identify an additional factor contributing to this degradation, termed the K-skewed-traversal problem: certain hop distances are disproportionately emphasized during aggregation, with this emphasis intensifying as the number of layers grows.  To address this, we introduce an algorithm called Hop-wise Graph Attention Network (HGAT) that ensures uniform aggregation across hops to eliminate the K-skewed-traversal problem, and employs a hop-wise attention mechanism to adaptively prioritize specific hop distances. We theoretically prove that HGAT removes this skewness by balancing contributions from different hop distances before applying hop-wise attention. Moreover, in our extensive empirical evaluation\footnote{\scriptsize{The implementation is available at \url{https://drive.proton.me/urls/W9RNJD36ZG\#xaFfnLDIA5go}}}, we observe notable improvement in terms of solution quality compared to the state-of-the-art GNN models, particularly with the increase of the number of layers.
\end{abstract}


\section{Introduction}
Graph neural networks (GNNs) \citep{ANewModelForLearningInGraphDomains, TheGNNModel} have become a central framework for learning from graph-structured data, where relational dependencies among entities are as important as the entities themselves. By propagating and transforming information over graph edges, GNNs provide a natural way to model complex node-to-node interactions in domains such as social networks \citep{GNNSocialRecommendation}, biological networks \citep{GNNBiology}, chemical systems \citep{GNNChemistry}, and multi-agent systems \citep{GNNMultiAgentSystem}. This ability to exploit relational structure has made GNNs an important tool for representation learning on irregular and non-Euclidean data.

A broad class of widely used GNN architectures follows the message-passing paradigm, including GCN \citep{gcn}, GraphSAGE \citep{graphsage}, and GAT \citep{gat}. These models differ in their specific aggregation rules, sampling strategies, or attention mechanisms, but they share a common computational principle: each node updates its representation by combining its own features with information aggregated from neighboring nodes \citep{WhenDoGNNsWork}. Through repeated application of this local aggregation process, a node can incorporate information from increasingly distant regions of the graph.

Many graph-learning tasks require such non-local information. For example, in molecular graphs, a chemical property may depend on interactions between atoms that are not directly adjacent but are located in distant parts of the molecule \citep{QuantumChemistryStructuresAndPropertiesOf134KiloMolecules, NeuralMessagePassingForQuantumChemistry}. Stacking additional GNN layers is therefore a natural way to increase the receptive field of each node. In practice, however, increasing depth often yields limited benefit and may even degrade performance. We refer to this practical limitation as the \emph{problematic-radius phenomenon}: although deeper message passing expands the receptive field, the resulting representations do not necessarily exploit the added neighborhood information effectively. Two well-studied causes of this phenomenon are over-smoothing \citep{DeeperInsightsIntoGCNForSLearning, MeasuringAndRelievingTheOverSmoothingProblemForGNN, AComprehensiveSurveyOnGraphNeuralNetworks} and over-squashing \citep{OnTheBottleneckOfGraphNeuralNetworksAndItsPracticalImplications, OnOverSquashingInMessagePassingNN}. Over-smoothing occurs when repeated propagation makes node representations increasingly indistinguishable. Over-squashing occurs when information from an exponentially growing neighborhood must be compressed into a fixed-dimensional representation, weakening the influence of distant nodes.

In this work, we identify an additional factor that contributes to the problematic-radius phenomenon in standard message-passing GNNs. We call this the \emph{$K$-skewed-traversal problem}. The issue arises because stacking $K$ layers does not simply integrate information once from each hop distance. Instead, due to the recursive structure of message passing, nodes at different hop distances may be integrated a different number of times when forming a target node representation. Moreover, this imbalance depends on the local subgraph structure around the target node. As a result, one node may implicitly emphasize its first-hop neighbors more strongly than its second-hop neighbors, while another node may exhibit a different hop-wise emphasis pattern. This hop-wise imbalance becomes more pronounced as the number of layers increases, making deep message passing less reliable as a mechanism for learning consistent multi-hop patterns.

Importantly, the $K$-skewed-traversal problem is not an explicit modeling choice. It is an unintended consequence of the standard aggregation process used in common message-passing architectures. In GCN and GraphSAGE, this imbalance arises from repeated neighborhood aggregation itself. In GAT, although attention is used to weight neighboring nodes, the attention mechanism is still applied within a recursive message-passing computation in which hop-wise contributions may already be structurally imbalanced. Thus, the problem is distinct from learned attention weights: it concerns the computational paths through which information from different hop distances reaches the final node representation.

To address this issue, we introduce the \emph{Hop-wise Graph Attention Network} (HGAT). Instead of recursively mixing neighborhood information layer by layer, HGAT explicitly separates the aggregation of nodes at each hop distance. For every target node, HGAT constructs hop-specific summaries from its $0$-hop through $K$-hop neighborhoods, ensuring that each hop is first represented through a controlled aggregation step. These hop-wise summaries are then combined using a learnable attention mechanism, allowing the model to adaptively prioritize the hop distances most useful for the downstream task. In this way, HGAT separates two concerns that are entangled in standard message passing: obtaining balanced hop-wise representations and learning task-dependent importance weights over those representations. We do not claim that this removes all known sources of deep-GNN degradation; rather, HGAT is designed to address the specific hop-wise imbalance introduced by recursive message passing.

We make the following contributions. First, we formalize the $K$-skewed-traversal problem as a hop-wise imbalance in the integration of node information under standard message-passing computation. Second, we analyze how this imbalance varies across hop distances, local graph structures, and network depth. Third, we propose HGAT, a hop-wise aggregation and attention architecture designed to mitigate unintended traversal skewness while preserving the ability to learn task-adaptive hop importance. Finally, we empirically evaluate HGAT on node classification benchmarks and show that it maintains more stable performance than standard message-passing baselines as the effective hop range increases.

The remainder of this paper is organized as follows. Section~\ref{sec:problemForm} describes the $K$-skewed-traversal problem and develops its formal characterization. Section~\ref{sec:HGAT} presents the HGAT architecture and theoretical analysis. Section~\ref{sec:experimentalRes} reports the empirical evaluation. Section~\ref{sec:colclusion} concludes with future directions.

\section{Problem Formulation}\label{sec:problemForm}\vspace{-2.5mm}
In this section, we formulate the computational setting used to analyze hop-wise integration in message-passing GNNs. We first introduce a Generalized GNN Framework (GGNNF), an analytical abstraction that captures the common representation-update pattern shared by GCN, GraphSAGE, and GAT. We then use this framework to define the K-skewed-traversal problem, where information from different hop distances can be structurally integrated with unequal frequency during recursive message passing.

\vspace{-2.5mm}

\subsection{Generalized GNN Framework (GGNNF)}\label{subsec:grneralizedGNNFramework}
\vspace{-2.5mm}
Motivated by the representation-generation algorithm used in GraphSAGE, we formulate a Generalized GNN Framework (GGNNF) to capture the common representation-generation mechanism underlying representative message-passing GNN architectures, including GCN, GraphSAGE, and GAT. Although these methods differ in their aggregation rules, sampling strategies, and attention mechanisms, they share a common iterative message-passing procedure: each node updates its representation using information aggregated from its neighbors' previous representations together with its own previous representation. Here, the representation of a node refers to a vector embedding that maps the node to a point in a latent space, encoding both feature-based and structure-dependent information. This shared update procedure allows us to generalize their computational mechanisms, as shown in Algorithm~\ref{alg:generalizedGNN}.
\begin{algorithm}[t]
\caption{Representation generation of GGNNF}
\label{alg:generalizedGNN}
    \begin{algorithmic}[1]
    \Require Graph $\mathcal{G(V, E)}$; input features $\{\mathbf{x}_v, \forall v \in \mathcal{V}\}$; depth $K$; weight
    matrices $\mathbf{W}^k$, $\forall k \in \{1, \dots, K\}$; non-linearity $\sigma$; differentiable aggregator functions $AGGREGATE_k, \forall k \in \{1,\dots,K \}$; neighborhood function $\mathcal{N}:v \to 2^\mathcal{V} $
    \Ensure Vector representations $\mathbf{z}_v$ for all $v \in \mathcal{V}$
    \State $\mathbf{h}_v^0 \gets \mathbf{x}_v, \forall v \in \mathcal{V}$;
    \For{$k = 1\dots K$}
        \For{$v \in \mathcal{V}$}
            \State $\mathbf{h}^k_{
                        \mathcal{N}(v)
                        } \gets AGGREGATE_k(\{\mathbf{h}_u^{k-1}, \forall u \in \mathcal{N}(v)\})$
            \State $\mathbf{h}_v^k \gets \sigma(\mathbf{W}^k \cdot CONCAT(\mathbf{h}_v^{k-1}, \mathbf{h}^k_{\mathcal{N}(v)}))$
        \EndFor
        \State $\mathbf{h}_v^k \gets \mathbf{h}_v^k / \left\Vert \mathbf{h}_v^k \right\Vert_2$
    \EndFor
    \State $\mathbf{z}_v \gets \mathbf{h}_v^K, \forall v \in \mathcal{V}$
    \end{algorithmic}
\end{algorithm}

Algorithm~\ref{alg:generalizedGNN} takes a graph $\mathcal{G(V, E)}$ and the feature vectors $\mathbf{x}_v$ of all nodes $v \in \mathcal{V}$ as input. It begins by initializing each node representation $\mathbf{h}_v^0$ with the corresponding input feature $\mathbf{x}_v$ (Line 1). The outer loop then iterates over the layers from $1$ to $K$, where $K$ denotes the maximum hop distance from which a node can potentially receive information through repeated message passing (Line 2). At each layer $k$, every node $v$ aggregates information from its first-hop neighbors $\mathcal{N}(v)$ using the aggregation function $AGGREGATE_k$, producing the aggregated neighborhood vector $\mathbf{h}{\mathcal{N}(v)}^k$ (Line 4). This neighborhood information is then concatenated with the node’s previous representation $\mathbf{h}_v^{k-1}$ through the $CONCAT$ function. GraphSAGE, for example, defines several choices for $AGGREGATE_k$, including mean, LSTM, and pooling aggregators, and uses literal vector concatenation for $CONCAT$. In GGNNF, however, $AGGREGATE_k$ and $CONCAT$ are treated as abstract placeholders rather than fixed operations, allowing the framework to represent different message-passing architectures. The resulting combined representation is passed through a fully connected transformation with weight matrix $\mathbf{W}^k$, followed by the non-linear activation function $\sigma$, to produce the updated node representation $\mathbf{h}_v^k$ for the current layer (Line 5). The updated representation of each node is then normalized (Line 7). After all $K$ layers have been processed, the final output $\mathbf{z}_v$ is obtained as $\mathbf{h}_v^K$ for each node $v$ (Line 9).

Each model represented within GGNNF updates node representations by combining information from a node and its neighborhood. They differ primarily in how neighborhood information is selected, weighted, and aggregated. Below, we describe how GCN, GraphSAGE, and GAT instantiate the GGNNF abstraction:

\begin{description}[leftmargin=0cm]
\vspace{-2.5mm}
    \item[GCN:]In GCN, the node’s previous representation and its neighboring representations are combined through a normalized summation over $\mathcal{N}(v)\cup{v}$. Thus, the $AGGREGATE_k$ and $CONCAT$ operations in GGNNF can be instantiated by the following simplified update rule, which replaces Lines $4$ and $5$:
\vspace{-1mm}
\begin{equation}
   \mathbf{h}_v^k \gets 
\sigma(
    \mathbf{W}^k \cdot
        \frac{
              \sum_{u \in \mathcal{N}(v) \cup {v}}
              \mathbf{h}_u^{k-1}
        }
             {|\{v\}\cup \mathcal{N}(v)|
        }
) 
\end{equation}

\vspace{-2.5mm}

    \item[GraphSAGE:] In GraphSAGE, the node representation is updated by aggregating information from randomly sampled neighbors rather than from the full neighborhood. Specifically, for each node $v$, GraphSAGE draws $l$ independent samples uniformly at random from $\mathcal{N}(v)$ and applies the aggregation function only to the sampled representations. This modification replaces Line $4$ with:
\vspace{-1mm}

\begin{equation}
\mathbf{h}^k_{
    \mathcal{N}(v)
} \gets 
AGGREGATE_k(
    \{\mathbf{h}_u^{k-1}, \forall u \in \{u_1, u_2, u_3,\dots,u_l\stackrel{i.i.d}\sim Uniform(\mathcal{N}(v))\}\}
)    
\end{equation}

Here, $l$ denotes the number of independent samples drawn from the neighborhood of node $v$.
    
\vspace{-1mm}
            \item[GAT:] In GAT, the contribution of each node $u \in \mathcal{N}(v)\cup{v}$ to the updated representation of node $v$ is weighted by an attention coefficient $\alpha_{vu}$. This coefficient is learned through the attention mechanism and determines how strongly node $u$ contributes to node $v$ during aggregation. To stabilize the learning process and capture multiple relational patterns, multi-head attention \citep{AttentionIsAllYouNeed} is applied, where $M$ attention heads are executed in parallel \citep{gat}. Thus, Lines $4$ and $5$ are replaced with the following update rule:
\vspace{-1mm}

\begin{equation}
\mathbf{h}_v^k \gets 
\sigma(
    \frac{1}{M}
    \sum_{m=1}^{M}
    \sum_{u \in \mathcal{N}(v) \cup {v}} 
        \alpha_{vu}^m \mathbf{W}^{km} \mathbf{h}_u^{k-1}
)    
\end{equation}

\vspace{-1mm}
Here, $\alpha_{vu}^m$ represents the attention coefficient assigned by the $m$-th attention head to the contribution from node $u$ to node $v$, while $\mathbf{W}^{km}$ denotes the $k$-th layer weight matrix for the $m$-th attention head.
    
\end{description}
\vspace{-1mm} Thus, GGNNF provides a common computational lens for analyzing how GCN, GraphSAGE, and GAT propagate information across layers. In the next subsection, we use this abstraction to characterize how recursive neighborhood aggregation can induce unequal hop-wise integration frequencies, leading to the K-skewed-traversal problem.

\subsection{The K-skewed-traversal Problem}\label{sec:kSkewedProblem}\vspace{-1mm}
We now explain how the GGNNF described above can give rise to the K-skewed-traversal problem. We categorize GCN and GAT as deterministic GGNNF models in the sense that their computation graphs use a fixed neighborhood set at each layer. In contrast, GraphSAGE is treated as a randomized GGNNF model because it samples neighbors during neighborhood aggregation. We analyze these two cases separately.

\subsubsection{Deterministic GGNNF}
\begin{figure}[h]
  \centering
  \vspace{-3mm}
  \footnotesize
  \begin{subfigure}[b]{0.45\textwidth}
      \centering
        \input{figureTex/linearGraph}
        \caption{An example graph.}
        \label{subfig:linearGraph}
  \end{subfigure}
  \begin{subfigure}[b]{0.45\textwidth}
    \centering
                                    \resizebox{.78\textwidth}{!}{\input{figureTex/linearGraphComputationTwoLevelDeterministic}}
                                    \caption{The computation graph of $\mathbf{h}_a^2$ for the graph in Figure \ref{subfig:linearGraph}.}
                                    \label{subfig:compGraphForlinearGraph}
  \end{subfigure}
  \caption{An example graph and the computation graph of a node in that graph produced by deterministic GGNNF.}
\end{figure}
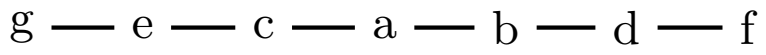

To illustrate how GGNNF generates the nodes' representation of a graph, let's consider the graph depicted in Figure~\ref{subfig:linearGraph}. To capture interactions from nodes that are, for example, two hops away, we stack two layers of a deterministic GGNNF, generating representations $\mathbf{h}_v^2$ for every node $v$. Focusing on node $\mathbf{a}$, its representation $\mathbf{h}_a^2$ is computed using its neighbor nodes' previous layer representation ($\mathbf{h}_b^1$ and $\mathbf{h}_c^1$), along with its own previous layer representation ($\mathbf{h}_a^1$). Node $b$'s representation $\mathbf{h}_b^1$, in turn, depends on its neighbor nodes' previous layer representation ($\mathbf{h}_a^0$ and $\mathbf{h}_d^0$) and its own previous layer representation ($\mathbf{h}_b^0$), and so on. We can visualize this iterative process through a computation graph, motivated by \citet{computationalGraph}, where the node's final representation is placed at the root, and the nodes' representations that the parent nodes' representations computationally depend on are placed as its children. The computation graphs demonstrate which nodes are structurally consulted in forming a target node’s representation, regardless of how their features are combined through an aggregation function. While the aggregation functions vary across models, our analysis focuses on the computation graph itself—i.e., which nodes appear in the aggregation paths and how frequently.

%\vspace{-4mm}
\begin{definition}[Computation Graph]
For a $K$-layer deterministic GGNNF and a target node $v$, the computation graph $\mathcal{C}_v^K$ is a directed acyclic graph (DAG) whose nodes correspond to graph-node representations at different layers. A directed edge from node $u$ at layer $\ell$ to node $w$ at layer $\ell+1$ exists if $w$ directly aggregates from $u$'s representation at layer $\ell$ according to the GGNNF framework (Algorithm~\ref{alg:generalizedGNN}, Line 4). The root of $\mathcal{C}_v^K$ is the final representation of the target node $v$ at layer $K$, and the leaf nodes correspond to graph nodes' initial representations at layer $0$.
\end{definition}
\vspace{-5mm}
\begin{definition}[Integration Count]
For a graph node $i$ and target node $v$, the integration count $t_v^i$ is the number of distinct computational paths from occurrences of $i$'s initial representation at layer $0$ to $v$'s final representation in $\mathcal{C}_v^K$.
\end{definition}
\vspace{-5mm}
\begin{definition}[Average Integration Count]
    The average integration count (AIC) for nodes at hop distance $k$ from $v$ is 
    \vspace{-2.5mm}
    \begin{equation}
    A_v^{k, K} =
    \frac{
        \sum\limits_{i \in H(k, v)} t_v^i
    }
    { 
        |H(k, v)|
    }    
    \label{eq:aic}
    \end{equation}
    where $H(k,v) = \{i \in \mathcal{V} : d(i,v) = k\}$ and $d(i,v)$ denotes the shortest path distance from $i$ to $v$ in the original graph $\mathcal{G}$. We consider $A_v^{k,K}$ only for hop distances where $H(k,v)$ is non-empty.
    
\end{definition}

The computation graph for $\mathbf{h}_a^2$ is shown in Figure~\ref{subfig:compGraphForlinearGraph}. The graph shows that node $a$ (0-hop) is integrated 3 times, nodes $b$ and $c$ (1-hop) are integrated 2 times each, and nodes $d$ and $e$ (2-hop) are integrated once each. Thus, nodes at different hop distances are not structurally integrated with equal frequency when forming the final representation of node $a$. This uneven integration of neighbors at different hop distances can be measured using the average integration count (AIC), defined in Equation~\ref{eq:aic}. AIC quantifies how frequently nodes from each hop distance are structurally included in the computation graph of a target node representation. Specifically, for a node $i$ at hop distance $k$ from node $v$, the integration count $t_v^i$ records how many times $i$ appears in the computation paths leading to $\mathbf{h}_v^K$. The hop function $H(k,v)$ contains all nodes whose shortest path to $v$ is exactly $k$, i.e., the nodes that can be reached from $v$ in exactly $k$ hops. Therefore, $A_v^{k,K}$ measures the average integration count of nodes at hop distance $k$ in a $K$-layer GGNNF. This metric provides a structural measure of hop-wise traversal skewness: larger disparities in AIC values across hops indicate stronger imbalance in how often different hop distances are exposed to the target representation. Table~\ref{tab:AICComparisonStaticK} shows how AIC values differ for node $a$ across different hops.

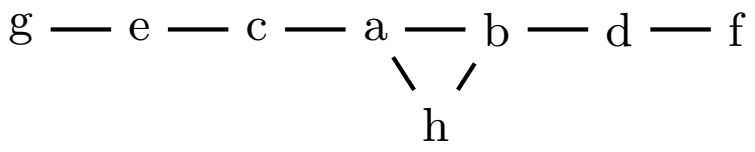
\begin{figure}[h]
\centering
\vspace{-3mm}
\footnotesize
    \begin{subfigure}[b]{0.30\textwidth}
        \centering
        \input{figureTex/linearGraphWithAddedNode}
        \caption{Produced graph by adding another node to Figure \ref{subfig:linearGraph}.}
        \label{subfig:linearGraphAddedOneNode}
    \end{subfigure}
    \hspace{20pt}
                                    \begin{subfigure}[b]{0.55\textwidth}
                                        \centering
                                        \resizebox{.97\textwidth}{!}{\input{figureTex/linearGraphAddedNodeComputationTwoLevelDeterministic}}
                                        \caption{The computation graph for $\mathbf{h}_a^2$ of the graph in the Figure \ref{subfig:linearGraphAddedOneNode}.}
                                        \label{subfig:compGraphForlinearGraphAddedOneNode}
                                    \end{subfigure}
    \caption{Produced graph by adding another node to Figure \ref{subfig:linearGraph} and the computation graph of a node in that graph produced by deterministic GGNNF.}
\end{figure}

Having established that AIC can differ across hop distances, we next examine whether it also depends on the local sub-graph structure. To this end, we add a new node $h$ connected to nodes $a$ and $b$. The updated graph and the corresponding computation graph for $\mathbf{h}_a^2$ are shown in Figure~\ref{subfig:linearGraphAddedOneNode} and Figure~\ref{subfig:compGraphForlinearGraphAddedOneNode}, respectively. In the updated computation graph, node $a$ (0-hop) is integrated 4 times, while nodes $b$, $h$, and $c$ (1-hop) are integrated 3, 3, and 2 times, respectively. Nodes $d$ and $e$ (2-hop) are still integrated once each. This example shows that changing the local sub-graph structure around the same target node can alter the hop-wise integration pattern, and consequently the corresponding AIC values, as reported in Table~\ref{tab:AICComparisonStaticK}.

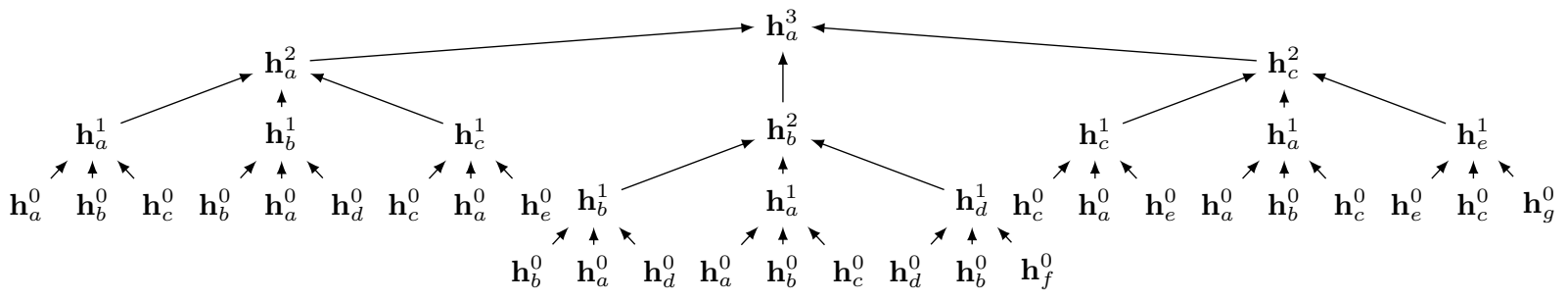
\begin{figure}[h]
    \centering
    \vspace{-3mm}
    \footnotesize
    \resizebox{.7\textwidth}{!}{\input{figureTex/linearGraphComputationThreeLevelDeterministic}}
    \caption{The computation graph for $\mathbf{h}_a^3$ of the graph in the Figure \ref{subfig:linearGraph} produced by the deterministic GGNNF.}
    \label{skibidi}
\end{figure}

\begin{table}[h]
\caption{Comparison of AIC values ($A_a^{k, K=2}$) for node $a$ with constant $K=2$ and varying $k$, for the graphs of Figure \ref{subfig:linearGraph} and Figure \ref{subfig:linearGraphAddedOneNode}, produced by the deterministic GGNNF.}
\label{tab:AICComparisonStaticK}
\begin{center}
\vspace{-3mm}
\footnotesize
\begin{tabular}{lll}
\multicolumn{1}{c}{\bf Different $k$}  &\multicolumn{1}{c}{\bf $K=2$ in original graph of Figure \ref{subfig:linearGraph}}  &\multicolumn{1}{c}{\bf $K=2$ in modified graph of Figure \ref{subfig:linearGraphAddedOneNode}}
\\ \hline \\
$k=0$ & 3 & 4 \\
$k=1$ & 2 & 2.67  \\
$k=2$ & 1 & 1 \\
\end{tabular}
\end{center}
\end{table}
\vspace{-3mm}
We also examine how AIC changes as the number of deterministic GGNNF layers increases. Starting from the original graph in Figure~\ref{subfig:linearGraph}, we extend the two-layer GGNNF to three layers, producing the final representation $\mathbf{h}_a^3$ for node $a$. The corresponding computation graph is depicted in Figure~\ref{skibidi}. In this computation graph, node $a$ (0-hop) is integrated 7 times, nodes $b$ and $c$ (1-hop) are integrated 6 times each, nodes $d$ and $e$ (2-hop) are integrated 3 times each, and nodes $g$ and $f$ (3-hop) are integrated once each. As reported in the third column of Table~\ref{tab:AICComparisonDifferentK}, increasing the number of layers increases the disparity among hop-wise AIC values, indicating stronger traversal skewness in the deeper deterministic GGNNF. 

\begin{table}[h]
\caption{Comparison of AIC values ($A_a^{k, K}$) for node $a$ with varying $k$ and $K$ on the same original graph of Figure \ref{subfig:linearGraph}, produced by the deterministic GGNNF}
\label{tab:AICComparisonDifferentK}
\begin{center}
\vspace{-2mm}
\footnotesize
\begin{tabular}{lll}
\multicolumn{1}{c}{\bf Different $k$}  &\multicolumn{1}{c}{\bf $K=2$}  &\multicolumn{1}{c}{\bf $K=3$}
\\ \hline \\
$k=0$& 3 & 7 \\
$k=1$& 2 & 6 \\
$k=2$& 1 & 3 \\
$k=3$& - & 1 \\
\end{tabular}
\end{center}
\end{table}

\subsubsection{Randomized GGNNF}
Instead of aggregating features from the entire neighbourhood, GraphSAGE selects 
a random subset of neighbours via uniform sampling. Consequently, Line 4 of 
Algorithm \ref{alg:generalizedGNN} is modified as shown in Equation \ref{eq:randomised_aggregate}.

\begin{equation}
\label{eq:randomised_aggregate}
\mathbf{h}^k_{
    \mathcal{N}(v)
} \gets 
AGGREGATE_k(
    \{\mathbf{h}_u^{k-1},
    \forall u \in \{u_1, u_2, u_3,\dots,u_l\stackrel{i.i.d}\sim Uniform(\mathcal{N}(v))\}\}
)
\end{equation}

In Equation \ref{eq:randomised_aggregate}, $l$ denotes the size of the independent random sample drawn from the 
neighbourhood of node $v$. We now analyse the implications of this sampling 
strategy on the representation learning process.

To illustrate how a randomised GGNNF generates node representations, consider 
again the graph depicted in Figure \ref{subfig:linearGraph}. To capture 
second-hop interactions, we instantiate a two-layer randomised GGNNF, 
generating representations $\mathbf{h}_v^2$ for all $v \in \mathcal{V}$. 
Assume a sample size of $l=1$. For node $a$, its updated representation 
$\mathbf{h}_a^2$ is computed using its own previous representation 
($\mathbf{h}_a^1$) with probability $1$, alongside its neighbours' prior 
representations ($\mathbf{h}_b^1$ and $\mathbf{h}_c^1$), each selected with 
probability $\frac{1}{2}$. 

In turn, $\mathbf{h}_b^1$ depends on $\mathbf{h}_a^0$ and $\mathbf{h}_d^0$ 
(each with probability $\frac{1}{2}$) and $\mathbf{h}_b^0$ (with probability $1$). 
This recursive dependency is best visualised through a randomised computation 
graph. Here, the final node representation forms the root, whilst the 
representations upon which it computationally depends form the children, 
weighted by their respective sampling probabilities.

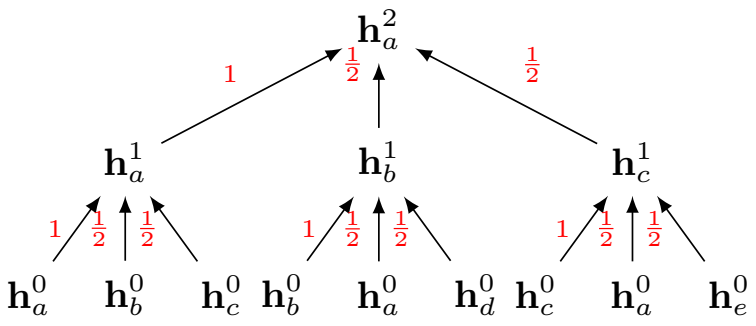
\begin{figure}[h]
    \centering
    \vspace{-3mm}
    \footnotesize
    \resizebox{.34\textwidth}{!}{\input{figureTex/linearGraphComputationTwoLevelRandom}}
    \caption{The computation graph of $\mathbf{h}_a^2$ for the graph in Figure  \ref{subfig:linearGraph} produced by the randomized GGNNF.}
    \label{subfig:compGraphForlinearGraphGraphSAGE}
\end{figure}

As illustrated in Figure \ref{subfig:compGraphForlinearGraphGraphSAGE}, the 
expected integration counts for node $a$ are heavily skewed. The target node 
itself (0-hop) is integrated $\frac{3}{2}$ times in expectation, its direct 
neighbours $b$ and $c$ (1-hop) are integrated once each, whilst the second-hop 
nodes $d$ and $e$ are integrated only $\frac{1}{4}$ times. Table 
\ref{tab:AICComparisonStaticKGraphSAGE} summarises these varying AIC values 
across different hop distances.

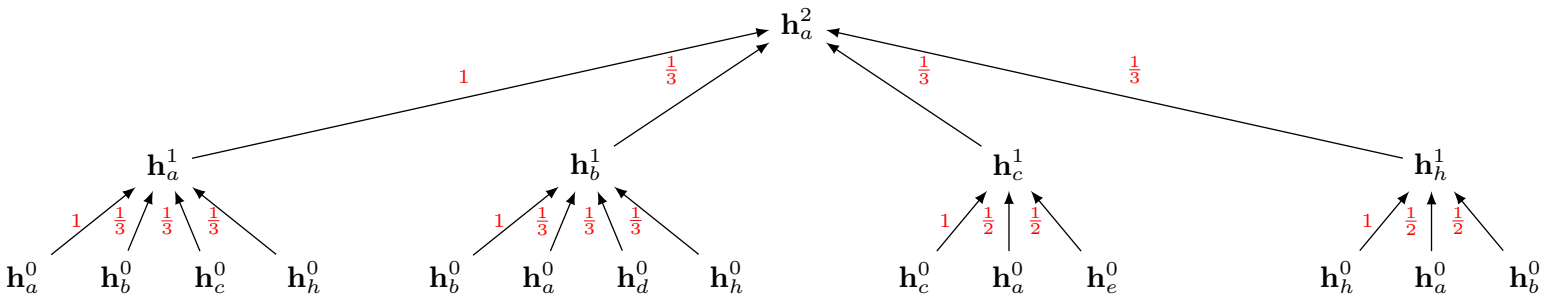
\begin{figure}[h]
    \centering
    \footnotesize
    \vspace{-3mm}
    \resizebox{.68\textwidth}{!}{\input{figureTex/linearGraphAddedNodeComputationTwoLevelRandom}}
    \caption{The computation graph for $\mathbf{h}_a^2$ of the graph in Figure \ref{subfig:linearGraphAddedOneNode} produced by randomized GGNNF, shows the effect of changing sub-graph structure on the average integration count.}
    \label{subfig:compGraphForlinearGraphAddedOneNodeRandomized}
    %\label{fig:Combination}
\end{figure}

To examine the influence of local topology on the AIC, we introduce a new node 
$h$ connected to $a$ and $b$ (Figure \ref{subfig:linearGraphAddedOneNode}). The 
updated computation graph (Figure 
\ref{subfig:compGraphForlinearGraphAddedOneNodeRandomized}) demonstrates a 
clear shift in expected integration frequencies: node $a$ (0-hop) is now 
integrated $\frac{13}{9}$ times, whilst the 1-hop neighbours $b$, $h$, and $c$ 
are integrated $\frac{5}{6}$, $\frac{7}{9}$, and $\frac{2}{3}$ times 
respectively. Second-hop nodes $d$ and $e$ contribute only $\frac{1}{9}$ and 
$\frac{1}{6}$ times. This confirms that the AIC is strictly dependent on the 
underlying sub-graph structure; altering the local topology fundamentally 
shifts the hop-wise integration patterns (Table 
\ref{tab:AICComparisonStaticKGraphSAGE}).

\begin{table}[h]
\caption{Comparison of AIC values ($A_a^{k, K=2}$) for node $a$ with constant $K=2$ and varying $k$, for the graphs of Figure \ref{subfig:linearGraph} and Figure \ref{subfig:linearGraphAddedOneNode}, produced by the randomized GGNNF}
\label{tab:AICComparisonStaticKGraphSAGE}
\begin{center}
\vspace{-3mm}
\footnotesize
\begin{tabular}{lll}
\multicolumn{1}{c}{\bf Different $k$}  &\multicolumn{1}{c}{\bf $K=2$}  &\multicolumn{1}{c}{\bf $K=3$}
\\ \hline \\
$k=0$ & 1.5 & 1.44 \\
$k=1$ & 1 & .76  \\
$k=2$ & .25 & .14 \\
\end{tabular}
\end{center}
\end{table}

Furthermore, we analyse the effect of network depth on the AIC. Extending the 
original randomised GGNNF to three layers yields the computation graph for 
$\mathbf{h}_a^3$ (Figure \ref{skibidiGraphSAGE}). In this deeper architecture, 
the expected integration of node $a$ increases to $\frac{5}{2}$, 1-hop nodes 
to $\frac{15}{8}$, 2-hop nodes to $\frac{3}{4}$, and 3-hop nodes to just 
$\frac{1}{8}$. As evidenced in the third column of Table 
\ref{tab:AICComparisonDifferentKRand}, adding further layers severely 
exacerbates the imbalance in AICs.

Crucially, these examples demonstrate that the $K$-skewed-traversal problem 
manifests even within trivial topologies such as linear graphs. In more 
complex, real-world networks with irregular node degrees, this structural bias 
persists and frequently intensifies. Additional examples detailing diverse 
graph topologies are provided in Appendix \ref{appdx:exampleGraphs} to 
substantiate this phenomenon empirically. 

   \begin{figure}[h]
    \centering
    \footnotesize
    \vspace{-3mm}
    \resizebox{.84\textwidth}{!}{\input{figureTex/linearGraphComputationThreeLevelRandom}}
    \caption{The computation graph for $\mathbf{h}_a^3$ of the graph in the Figure \ref{subfig:linearGraph} produced by randomized GGNNF.}
    \label{skibidiGraphSAGE}
\end{figure}
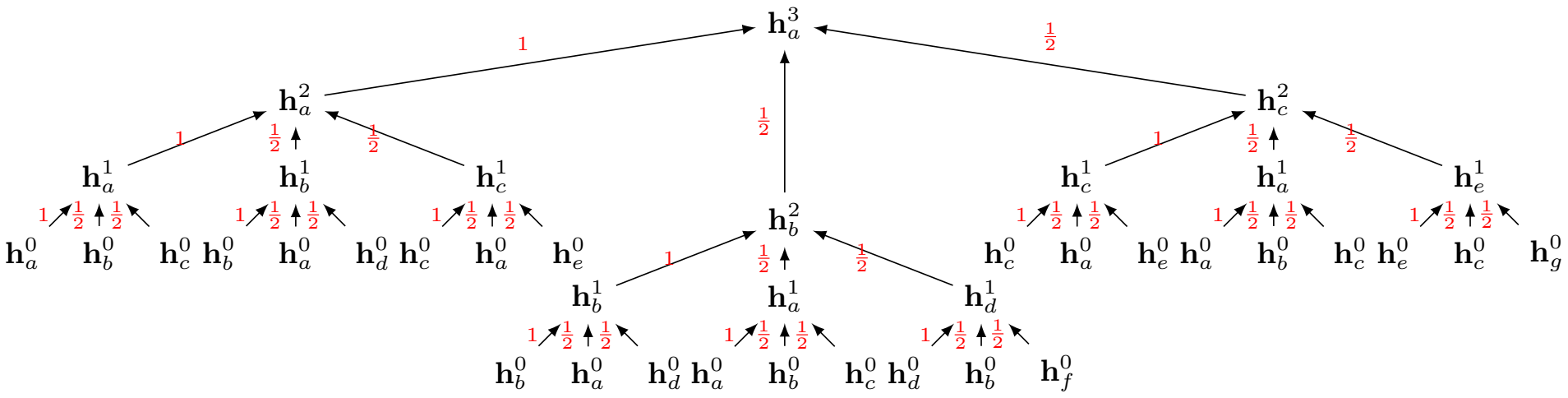  
\begin{table}[h]
\footnotesize
\caption{Comparison of AIC values ($A_a^{k, K}$) for node $a$ with varying $k$ and $K$ on the same original graph of Figure \ref{subfig:linearGraph}, produced by the randomized GGNNF}
\label{tab:AICComparisonDifferentKRand}
\begin{center}
\vspace{-3mm}
\begin{tabular}{lll}
\multicolumn{1}{c}{\bf Different $k$}  &\multicolumn{1}{c}{\bf $K=2$}  &\multicolumn{1}{c}{\bf $K=3$}
\\ \hline \\
$k=0$& 1.5 & 2.5 \\ 
$k=1$& 1   & 1.875 \\ 
$k=2$& .25 & .75 \\ 
$k=3$& -   & .125 \\
\end{tabular}
\end{center}
\end{table}

Building upon this analysis of both deterministic and randomised GGNNFs, the following theorems prove 
that the $K$-skewed-traversal problem is strictly inherent to the GGNNF 
architecture for any generic graph, rather than a topological anomaly of the 
preceding examples:

\begin{definition}[Generic Graph]
    A graph $\mathcal{G} = (\mathcal{V}, \mathcal{E})$ is generic if it has no non-trivial automorphisms that preserve all hop-distance sets $H(k,v)$ for all nodes $v$. This excludes highly symmetric graphs (e.g., complete graphs, infinite regular lattices) but includes virtually all real-world graphs encountered in practice.
\end{definition}

\begin{theorem}
\label{thm:Theorem1}
     For any generic graph $\mathcal{G(V,E)}$ and a $K$-layer deterministic GGNNF with $K > 1$, there exist hop distances $k_1, k_2 \in [0, K]$ with $k_1 \neq k_2$ such that for some node $v \in \mathcal{V}$: $A_v^{k_1, K} \neq A_v^{k_2, K}$
\end{theorem}

\begin{proof}
    Consider any node $v$ in a generic graph and the computation graph $\mathcal{C}_v^K$ for a $K \geq 1$ layer GGNNF. We will show that the integration count for the $0$-hop neighbors (which includes $v$ itself) differs from the $K$-hop neighbors.

    Step 1: Integration count for 0-hop.
    
    \noindent Node v (the only 0-hop neighbor of itself) appears in the computation graph at layer 0 as an initialization and is subsequently included in the aggregation at every layer $1, 2, \ldots, K$ (either directly or through concatenation with neighborhood aggregations). The GGNNF algorithm (Line 5 of Algorithm 1 in the paper) computes:
    \begin{equation}
    \mathbf{h}_v^k \gets \sigma(\mathbf{W}^k \cdot CONCAT(\mathbf{h}_v^{k-1}, \mathbf{h}^k_{\mathcal{N}(v)}))    
    \end{equation}
    
    \vspace{-3mm}
    \noindent This means $\mathbf{h}_v^{k-1}$ is always concatenated and passed through the transformation, creating at least one integration path per layer. Therefore, $v$ has at least $K$ distinct paths in $\mathcal{C}_v^K$ from layers 1 through $K$.
    
    Thus: $t_v^v \geq K$

    \begin{equation}
    A_v^{0, K} = \frac{t_v^v}{1} = t_v^v \ge K    
    \end{equation}

    Step 2: Integration count for $K$-hop.
    
    \noindent Nodes $i \in H(K, v)$ at $K$-hop distance are only reachable through depth-$K$ paths in the original graph. In the computation graph, they can only be integrated starting at layer $K$ (since reaching them requires $K$ hops). Each node at $K$-hop distance appears as a leaf in $\mathcal{C}_v^K$ and contributes through exactly one aggregation path at layer $K$ (the aggregation that includes nodes at distance $K$).
    
    \noindent Therefore, for each $i \in H(K, v)$:
    \begin{equation}
        t_v^i=1    
    \end{equation}

    \begin{equation}
    A_v^{K, K} =
    \frac{
        \sum\limits_{i \in H(k, v)} 1
    }
    { 
        |H(k, v)|
    } = 1    
    \end{equation}

    Step 3: Comparison.
    
    \noindent For any generic graph with $K \geq 1$:
    \begin{equation}
        A_v^{0, K} \geq K > 1 = A_v^{K, K}    
    \end{equation}

    \noindent Therefore, $A_v^{0, K} \neq A_v^{K, K}$, establishing the existence of distinct hop distances with different AICs.
    
    \noindent Thus, Theorem~\ref{thm:Theorem1} is proven.

\end{proof}

Theorem~\ref{thm:Theorem1} shows that GGNNFs prioritize certain hop neighbors over others when producing node representations. When a node integrates information from nodes of multiple hops, GGNNFs give some hops higher priority than others.

\begin{theorem}
\label{thm:Theorem2}
    For any generic graph $\mathcal{G(V,E)}$ and a $K$-layer deterministic GGNNF with $K \geq 1$, and any two distinct nodes $u, v \in \mathcal{V}$ with different local graph structures, there exists a hop distance $k \in [0, K]$ such that: $A_u^{k, K} \neq A_v^{k, K}$
\end{theorem}

\begin{proof}
    We prove this by showing that the AIC distribution is determined by each node's local graph structure, and that structurally distinct nodes must have different AICs for at least one hop.
    
    Step 1: AIC depends on neighborhood structure.
    
    The integration count $t_w^i$ for any node $i$ contributing to node $w$'s representation is determined entirely by the computation graph $\mathcal{C}_w^K$, which is constructed from the shortest path distances from $i$ to $w$ in the original graph and the neighborhood aggregation mechanism (which aggregates all neighbors at each hop).
    
    For a node $w$, the computation graph $\mathcal{C}_w^K$ depends only on the induced subgraph of radius $K$ centered at $w$, denoted $G_w^K$.

    Step 2: Different local structures imply different induced subgraphs.
    
    If nodes $u$ and $v$ have different local graph structures, their induced subgraphs $G_u^K$ and $G_v^K$ differ. This means either:
    \begin{enumerate}
        \item They have different degree sequences within their $K$-hop neighborhoods, OR
        \item They have different connectivity patterns among their neighbors, OR
        \item The distribution of nodes at various hop distances differs.
    \end{enumerate}

    Step 3: Different induced subgraphs imply different AIC distributions.
    
    Consider the hop-0 neighbors (just the nodes themselves). Since $u \neq v$, they are different nodes. Their position in the graph determines how many times they are integrated. More generally, consider any hop $k$ where the induced subgraph differs. The induced subgraph determines $|H(k, w)|$ and the integration counts $t_w^i$ for nodes in $H(k, w)$. For a generic example, suppose $u$ has degree 3 and $v$ has degree 5. Then, at hop 1, the size $|H(1, u)| = 3$ and $|H(1, v)| = 5$. The integration counts for these neighbors will be affected by the different expansion patterns through the computation graph More rigorously, in deterministic GGNNF, nodes in $H(1, w)$ are aggregated at layer 1, and each contributes through all subsequent aggregations. The total number of paths they accumulate depends on the structure of nodes beyond them. Since $|H(1,u)| \neq |H(1,v)|$ (in the generic case), and these nodes have different expansion patterns:

    \begin{equation}
    A_u^{1, K} =
    \frac{
        \sum \text{integrations of 1-hop neighbors of } u
    }
    { 
        |H(1, u)|
    } \ne 
    \frac{
        \sum \text{integrations of 1-hop neighbors of } v
    }
    { 
        |H(1, v)|
    } =
    A_v^{1, K}    
    \end{equation}

    Step 4: Handling symmetric cases.
    
    For degenerate cases where $u$ and $v$ have identical local structures (e.g., in highly symmetric graphs like regular lattices), $A_u^{k,K} = A_v^{k,K}$ for some or all hops. However, such graphs are not generic. For any generic graph (which comprises almost all real-world graphs), distinct nodes have different local structures and therefore different AIC distributions.
    
    Thus, Theorem~\ref{thm:Theorem2} is proven for generic graphs.
    
\end{proof}

Theorem~\ref{thm:Theorem2} further shows that priority is influenced by the nodes' sub-graph structure. It means that the priorities depend on the nodes' sub-graph structure: a GGNNF may prioritize a node's first hop neighbors over the second hop's, whereas the same GGNNF may prioritize the opposite for another\;node.

\begin{theorem}
\label{thm:Theorem3}
    For any node $v$ in a generic graph $\mathcal{G(V,E)}$ and any two depths $K > L \geq 0$ in a deterministic GGNNF, for all hop distances $k \in [0, \min(K, L)]$: $A_v^{k, K} \ge A_v^{k, L}$ with strict inequality for at least one such $k$.
\end{theorem}
\begin{proof}
    Step 1: Computation graph inclusion.
    
For a node $v$, let $\mathcal{C}_v^L$ and $\mathcal{C}_v^K$ be the computation graphs for $L$- and $K$-layer GGNNF respectively, with $K > L$.

Lemma: Every node $i$ and every path from $i$ in $\mathcal{C}_v^L$ appears in $\mathcal{C}_v^K$.

Proof of Lemma: The computation graphs are constructed inductively:

\begin{itemize}
    \item Layer 0: Both include the same initial representations
    \item Layer $\ell$ in $\mathcal{C}_v^L$: Nodes aggregate from their neighbors' layer $\ell-1$ representations
    \item Layer $\ell$ in $\mathcal{C}_v^K$: Nodes aggregate from their neighbors' layer $\ell-1$ representations using the same mechanism.
\end{itemize}
For layers $1, \ldots, L$ the computation in $\mathcal{C}_v^K$ is identical to that in $\mathcal{C}_v^L$ (same GGNNF operations applied). Thus, the induced subgraph of $\mathcal{C}_v^K$ up to layer $L$ is isomorphic to $\mathcal{C}_v^L$.
All paths from layer 0 to layer $L$ in $\mathcal{C}_v^L$ are preserved in $\mathcal{C}_v^K$.

Step 2: New paths in deeper computation graphs.

For layers $L+1, \ldots, K$ in $\mathcal{C}_v^K$, additional aggregation occurs. Each layer $\ell > L$ introduces new integration paths by aggregating from previously computed representations, extending the reach to $(L+1)$-hop, $(L+2)$-hop, etc. neighbors in the original graph.

However, for nodes at hop distance $k \leq L$, which were already included in $\mathcal{C}_v^L$, the extra layers $L+1, \ldots, K$ create additional paths to these nodes (by incorporating them through intermediate neighbors in deeper aggregations).
Therefore, for any $i \in H(k, v)$ with $k \leq L$:
\begin{equation}
t^i_v \text{ in } \mathcal{C}_v^K \ge t^i_v \text{ in } \mathcal{C}_v^L    
\end{equation}

Step 3: AIC monotonicity.

Summing over all nodes in $H(k, v)$:

\begin{equation}
\sum_{i \in H(k, v)} t^i_v \text{ in } \mathcal{C}_v^K \ge \sum_{i \in H(k, v)} t^i_v \text{ in } \mathcal{C}_v^L    
\end{equation}

Since $|H(k,v)|$ is the same regardless of $K$ or $L$:
\begin{equation}
A_v^{k, K} = \frac{\sum_{i \in H(k, v)} t^i_v \text{ in } \mathcal{C}_v^K}{H(k, v)} \ge \frac{\sum_{i \in H(k, v)} t^i_v \text{ in } \mathcal{C}_v^L}{H(k, v)} = A_v^{k, L}
\end{equation}

This holds for all $k \in [0, \min(K, L)]$.

Step 4: Strict inequality for at least one hop.

For a generic graph (one without degenerate symmetries), the additional layers $L+1, \ldots, K$ create new integration paths that reach $v$ through $k$-hop neighbors for at least one value of $k \in [0, L]$.
Specifically, consider $k = \min(K, L)$. Nodes at this hop distance in $\mathcal{C}_v^K$ can be reached through new paths that involve the intermediate layers $L+1, \ldots, K$.
In a generic graph, at least one such hop (typically the boundary hops) will accumulate strictly more integration paths:

\begin{equation}
t^i_v \text{ in } \mathcal{C}_v^K \ge t^i_v \text{ in } \mathcal{C}_v^L \text{ for some } i\in H(k,v)    
\end{equation}

Therefore
$A_v^{k,K} > A_v^{k, L} \text{ for at least one } k \in [0, min(K, L)]$.

Thus, Theorem~\ref{thm:Theorem3} is proven.
\end{proof}

Finally, Theorem~\ref{thm:Theorem3} shows that increasing network depth does not mitigate this imbalance. Instead, deeper GGNNFs preserve or amplify the disparity in hop-wise integration counts, thereby exacerbating the K-skewed-traversal problem.

These Theorems describe the fundamental properties of the K-skewed-traversal problem in any graphs which are not restricted to specific cases but are inherent to GGNNF models.

The objective of this paper is to develop a method that effectively addresses the K-skewed-traversal problem in GGNNF. To achieve this, we aim to ensure that each hop distance contributes uniformly to the node representation, maintaining an Average Integration Count (AIC) of 1 across all layers:
\begin{equation}
    \forall v \in \mathcal{V}, \forall k \in [0, K]: A_v^{k, K} = 1
\end{equation}
This uniform integration approach eliminates skewed prioritization across different hop distances. Additionally, we aim to adaptively adjust the importance of each hop during training, with the overall goal of enhancing representation learning and significantly improving performance, particularly in deep GNN architectures.

\section{The Hop-wise Graph Attention Network (HGAT) Algorithm}\label{sec:HGAT}
To resolve the $K$-skewed-traversal problem inherent in standard GGNNFs, we 
introduce the Hop-wise Graph Attention Network (HGAT). HGAT enforces uniform 
aggregation across distinct hop distances (formally proven in Theorem 
\ref{thm:Theorem4}) and incorporates a learnable hop-wise attention mechanism. 
This decoupled architecture allows the model to adaptively prioritise specific 
hop distances, thereby enhancing node representations for downstream tasks 
such as node classification and link prediction.

\subsection{Algorithm Description}\label{sec:algoDesc}
As established, standard GGNNFs recursively aggregate information across 
multiple hops, inadvertently inducing a skewed Average Integration Count (AIC) 
in deep architectures. This structural bias fundamentally degrades the quality 
of the learned representations.

To rectify this, HGAT operates in two sequential phases: Uniform Aggregation 
Across Hops (Phase 1), followed by a Hop-wise Attention Mechanism (Phase 2).

\begin{description}[leftmargin=0cm]
\vspace{-2mm}
    \item[Uniform Aggregation Across Hops (Phase 1):] Rather than recursively 
    mixing representations layer-by-layer, HGAT isolates each hop. To construct 
    a target node's representation, we independently extract its $k$-hop 
    neighbourhoods (for $k \in \{0, \dots, K\}$) and compute hop-specific 
    summaries by directly aggregating the features of nodes situated at that 
    exact hop distance. This step bypasses the recursive skewness characteristic 
    of GGNNFs, guaranteeing that information from each hop distance is 
    integrated uniformly.
    
    \item[Hop-wise Attention Mechanism (Phase 2):] The discrete hop-wise 
    summaries are subsequently combined via a learnable attention mechanism. 
    This allows the network to adaptively calibrate the importance of specific 
    hop distances conditioned on the requirements of the downstream task.
\end{description}

\begin{algorithm}[h!]
\caption{Representation generation of HGAT}
\label{alg:proposedGNN2}
    \begin{algorithmic}[1]
    \Require Graph $\mathcal{G(V, E)}$; input features $\{\mathbf{x}_v, \forall v \in \mathcal{V}\}$; depth $K$; weight matrices $\mathbf{W}^k$, $\forall k \in \{0, \dots, K\}$; non-linearity $\sigma$; differentiable aggregator functions $AGGREGATE_k, \forall k \in \{1,\dots,K \}$; hop function $H:(k, v) \to \text{set of node $v$'s $k$'th hop neighborhood}$
    \Ensure Vector representations $\mathbf{z}_v$ for all $v \in \mathcal{V}$
    \State $\mathbf{h}_v^0 \gets \mathbf{x}_v, \forall v \in \mathcal{V}$;
    \For{$v \in \mathcal{V}$}
        \For{$k = 0\dots K$}
            \State  $\mathbf{c}_v^k \gets AGGREGATE(\mathbf{x}_v, \forall v \in H(k, v))$
            \Comment{Mean or sum aggregation}
            \State $\mathbf{n}_v^k \gets \sigma(\mathbf{W}^k \cdot \mathbf{c}_v^k)$
             %\State $n^k_v \gets \sigma(\mathbf{W}^k \cdot \frac{\sum_{u \in H(k, v)} x_u}{||H(k, v)||})$
             \Comment{Compute hop-wise summary}
        \EndFor
        \For{$k = 0\dots K$}
                \State $\lambda_k \gets \frac{e^{\lambda_k}}{\sum_{i=0}^{K} e^{\lambda_i}}$
                \Comment{Learn attention weights}
        \EndFor
        \State $\mathbf{h}_v^K \gets \sum_{k=0}^K \lambda_k \mathbf{n}_v^k$
    \EndFor
    \State $\mathbf{z}_v \gets \mathbf{h}_v^K, \forall v \in \mathcal{V}$
    \Comment{Compute final node representation}
    \end{algorithmic}
\end{algorithm}
\begin{figure}[h!]
    \centering
    \footnotesize
    \vspace{-2mm}
    \includegraphics[scale=.75]{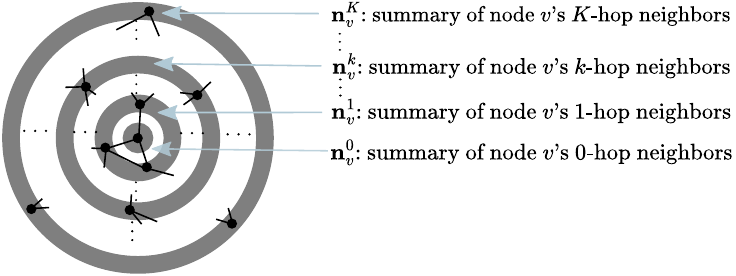}
      \caption{HGAT creates separate summaries of a node's every neighboring hops, including the node itself, and integrates these summaries to generate node representations.}
    \label{fig:methodFigure}
    %\Description{HGAT creates separate summaries of a node's every neighboring hops, including the node itself, and integrates these summaries to generate node representations.}
\end{figure}
Algorithm \ref{alg:proposedGNN2} describes the forward propagation process in HGAT, which generates node representations while resolving the K-skewed-traversal problem. For every node $v \in \mathcal{V}$, the 
initial representation $\mathbf{h}_v^0$ is set to its raw input features 
$\mathbf{x}_v$ (Line 1). The primary execution loop (Lines 2--11) then iterates 
over every node. Within this, the first inner loop (Lines 3--6) generates $K + 1$ 
distinct hop-specific summaries. Specifically, the $k$-th summary of node $v$ 
is constructed by:
\begin{enumerate}[label=(\roman*),leftmargin=.5cm]
    \item Aggregating the features of all nodes in the $k$-hop neighborhood of $v$ in Line $4$: 
    \begin{equation}
    \mathbf{c}_v^k \gets AGGREGATE(\mathbf{x}_v, \forall v \in H(k, v))   \end{equation}
    
    \item Transforming it using a weight matrix $\mathbf{W}^k$ followed by a non-linear activation function $\sigma$ in Line $5$: 
    \begin{equation}
    \mathbf{n}_v^k \gets \sigma(\mathbf{W}^k \cdot \mathbf{c}_v^k)    
    \end{equation}
    
\end{enumerate}
The creation of the separate hop-specific summaries is depicted in Figure \ref{fig:methodFigure}. The aggregation function in Line~$4$ can be any differentiable operation, such as mean or sum. We refer to the version of HGAT that uses mean aggregation as HGAT-mean, and the version that uses sum aggregation as HGAT-sum. To generate hop-specific summaries, $k$-hop neighborhoods are computed using breadth-first search (BFS), or equivalently depth-limited DFS, up to depth $k$. Assuming an average branching factor $D>1$, the number of nodes visited when computing the $k$-hop neighborhood of a node is approximately $O\left(\frac{D^{k+1}-1}{D-1}\right)$. This computation is naturally parallelizable, since the $k$-hop neighborhood of each node can be computed independently of those of other nodes. In practice, we precompute these neighborhoods before model training, which keeps the approach scalable for moderately sized graphs. This step completes Uniform Aggregation Across Hops (Phase 1).

After the hop-wise summaries $\mathbf{n}_v^k$ are computed for each hop, the algorithm proceeds to the Hop-wise Attention Mechanism (Phase 2). In this phase, the attention weights $\lambda_k$ determine the contribution of each hop-specific summary $\mathbf{n}_v^k$ to the final node representation. These weights are learned during training, and Line~$8$ applies a softmax function to normalize them so that they sum to $1$. This allows the model to assign different importance to different hop distances while maintaining a well-defined convex combination of hop-wise summaries.

\begin{equation}
\lambda_k \gets \frac{e^{\lambda_k}}{\sum_{i=0}^K e^{\lambda_i}}    
\end{equation}

Line 10 computes the final node representation as a weighted sum of the hop-wise summaries. The weights, determined by the attention mechanism, control the contribution of each hop-wise summary—higher attention weights result in a greater influence of the corresponding summary on the weighted sum. The weighted sum of the hop-wise summaries is computed as:
\begin{equation}
    \mathbf{h}_v^K \gets \sum_{k=0}^K \lambda_k \mathbf{n}_v^k
\end{equation}
Overall, HGAT addresses a key limitation of existing GGNNF architectures by reducing the skew in hop-wise contributions and allowing the model to learn which hop distances are most informative for a given task. By constructing separate summaries for different hops and combining them through a learnable attention mechanism, HGAT avoids forcing distant-hop information to pass through repeated recursive aggregation steps before contributing to the final representation. This leads to a more balanced integration of neighborhood information while preserving the model's ability to adaptively emphasize the most relevant structural and feature signals during training. As a result, HGAT improves the expressive flexibility of GNNs, particularly in deeper architectures where hop-wise contribution imbalance can become more pronounced. Theorem~4 formalizes how Uniform Aggregation Across Hops (Phase~1) mitigates the $K$-skewed-traversal problem by establishing balanced hop-wise summaries, which then serve as the input to the Hop-wise Attention Mechanism (Phase~2).

%\section{Theoretical Analysis}\label{sec:TheoAnalysis}

\begin{theorem}
\label{thm:Theorem4}
    \textcolor{black}{HGAT ensures AIC value of 1 in Uniform Aggregation Across Hops (Phase 1) before it applies Hop-wise Attention Mechanism (Phase 2).}
    \begin{equation}
        \forall v \in \mathcal{V}, \forall k \in [0, K]: A_v^{k, K} = 1
    \end{equation}
\end{theorem}
\begin{proof}
    \begin{figure}[t]
        \centering
        \vspace{-5mm}
        \footnotesize
         \resizebox{0.43\textwidth}{!}{\input{figureTex/proofFigure}}
        \caption{The computation graph produced during Uniform Aggregation Across Hops (Phase 1) of HGAT.}
        \label{fig:proofFigure}
        %\Description{The illustration of genetic computation graph produced by HGAT.}
    \end{figure}
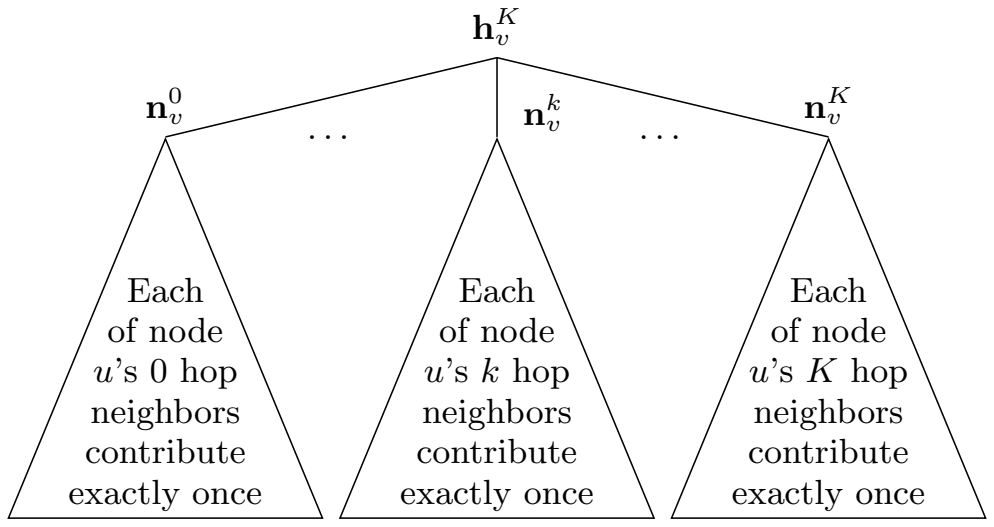   
    Let’s consider a node $v$ for which we are generating a representation integrating information up to $K$-hops, meaning we are interested in calculating $\mathbf{h}_v^K$, the final representation of node $v$. This representation $\mathbf{h}_v^K$ is computed from the hop-wise summaries $\mathbf{n}_v^0, \mathbf{n}_v^1, \dots , \mathbf{n}_v^k, \dots , \mathbf{n}_v^{K-1}, \mathbf{n}_v^K$, where $\mathbf{n}_v^k$ represents the summary of nodes at the $k$-th hop. The computation graph is shown in Figure \ref{fig:proofFigure}.
    
    AIC of node $v$ for the nodes in its $k$-th hop for a $K$ layer HGAT is $A_v^{k, K}$. A node $i$ of node $v$'s $k$ hop distance is integrated $t_v^i$ times. The set of all nodes from node $v$'s $k$ hop distance is given by the hop function $H(k, v)$. To compute the hop-wise summary $\mathbf{n}_v^k$,  we aggregate the features of all nodes at the $k$-hop distance from node $v$.
    
    AIC $A_v^{k, K}$ is calculated as:
    \begin{equation}
    A_v^{k, K} = 
    \frac{
        \sum\limits_{i \in H(k, v)} t_v^i
        }
        { 
        |H(k, v)|
        }    
    \end{equation}
    
     The hop-wise summary, $\mathbf{n}_v^k$ is calculated by taking the summation or average of $v$'s $k$-th hop neighbors, unlike GGNNF where each neighboring node can contribute multiple times randomly (See Section \ref{sec:problemForm} and Section \ref{sec:HGAT} for detailed analysis). Consequently, each node $i$ within $k$-th hop neighborhood contributes to the summary exactly once in Phase 1, meaning $t_v^i = 1$. Thus, the sum simplifies to:          
            \begin{equation}
            A_v^{k, K} = \frac{\sum\limits_{i \in H(k, v)} 1}{|H(k, v)|} = \frac{|H(k, v)|}{|H(k, v)|} = 1    
            \end{equation}
        \end{proof}%\vspace{-3mm}
This theorem demonstrates that AIC for each hop in Uniform Aggregation Across Hops (Phase 1) is 1. Consequently, this phase effectively mitigates the K-skewed-traversal problem inherent in GGNNF models by ensuring that each hop distance contributes uniformly before applying the Hop-wise Attention Mechanism (Phase 2). This prevents HGAT's attention weights from being applied to already skewed node representations.\vspace{-1mm}

\section{Experimental Evaluation}\label{sec:experimentalRes}\vspace{-1mm}
This section evaluates the proposed Hop-wise Graph Attention Network (HGAT) on standard node classification tasks, comparing its performance with GCN, GraphSAGE, and GAT (the detailed reason for selecting these datasets is discussed in Section \ref{sec:problemForm}). The primary objectives of the experiments are to 
\begin{enumerate*}[label=(\roman*)]
    \item demonstrate the effectiveness of the hop-wise attention mechanism, and
    \item validate the method's ability to mitigate the K-skewed-traversal problem.
\end{enumerate*}

We evaluate HGAT on seven benchmark datasets, whose statistics are summarized in Table~\ref{tab:datasetSummary}. We first consider three citation networks from the PyTorch Geometric framework \citep{PyTorchGeometric}: Cora, Citeseer, and Pubmed \citep{CoraCiteseerPubMed}. In these datasets, nodes represent documents, edges denote citation links, node features are bag-of-words document representations, and the task is node classification. We further include Wiki-CS, a Wikipedia-based benchmark for Graph Neural Networks. In this dataset, nodes correspond to Computer Science articles and edges represent hyperlinks between them. Node features are obtained by averaging pretrained GloVe word embeddings over article text \citep{wikics}, and the task is to classify articles into 10 branches of computer science.

We also evaluate HGAT on ogbn-arxiv, a directed citation network of Computer Science arXiv papers from the Microsoft Academic Graph (MAG) \citep{MAGogbnarxiv}. Nodes represent papers and directed edges represent citations. Node features are 128-dimensional vectors obtained by averaging skip-gram word embeddings over titles and abstracts \citep{skipgram}, and the task is to predict one of 40 subject areas. Finally, we include Amazon Computers and Amazon Photo, two subsets of the Amazon co-purchase graph \citep{amazonComputerPhoto}. In these datasets, nodes represent products and edges indicate frequently co-purchased items. Node features are bag-of-words encodings of product reviews, and labels correspond to product categories.

%The Amazon Computers and Amazon Photo networks from the “Pitfalls of Graph Neural Network Evaluation” paper. Nodes represent goods and edges represent that two goods are frequently bought together. Given product reviews as bag-of-words node features, the task is to map goods to their respective product category.
\begin{table}[h]
\footnotesize
\caption{Statistics of the dataset used in our experiment}
\label{tab:datasetSummary}
\begin{center}
\vspace{-3mm}
\begin{tabular}{lrrrr}
\multicolumn{1}{c}{\bf Dataset}  &\multicolumn{1}{c}{\bf Nodes}  &\multicolumn{1}{c}{\bf Edges}  &\multicolumn{1}{c}{\bf Features}  &\multicolumn{1}{c}{\bf Classes}
\\ \hline \\
Cora             &  2,708   &  10,556    &  1,433   & 7  \\
Citeseer         &  3,327   &  9,104     &  3,703   & 6  \\
Pubmed           &  19,717  &  88,648    &  500    & 3  \\
Wiki-CS          &  11,701  &  216,123   &  300    & 10 \\
ogbn-arxiv       & 169,343  &  1,166,243 &  128    & 40 \\
Amazon-Computers & 13,752   &  491,722   &  767    & 10 \\
Amazon-Photos    & 7,650    &  238,162   &  745    & 8
\end{tabular}
\end{center}
\end{table}

\vspace{-5mm}
\subsection{Impact of the K-skewed-traversal Problem on the Datasets}
To assess how the working procedure of the GGNNF introduces skewness in these datasets, we measure AIC of all nodes in each dataset. Since it is impractical to inspect AICs for all nodes simultaneously, we summarize the results by calculating the mean ($\mu_{A_v^{k, K}} = \frac{\sum_{u\in V}A_u^{k, K}}{|V|}$) and standard deviation ($\sigma_{A_v^{k, K}} = \sqrt{
    \frac{\sum _{u \in V} (A_u^{k, K} - \mu_{A_v^{k, K}})^2}
                {|V|}
}$) of the integration counts, where $A_v^{k, K}$ represents AIC of node $v$ at hop $k$ with $K$ layers GNN.

\begin{table}[t]
\centering
\footnotesize
\caption{Impact of varying hops ($k$) on the mean and standard deviation of the AICs (with static GGNNF layers $K = 4$)}
\label{impactStaticK}
\begin{minipage}{0.48\textwidth}
\centering
\begin{tabular}{lcrr}
\toprule
\textbf{Dataset} & \textbf{$k$} & $\mu_{A_v^{k, K}}$ & $\sigma_{A_v^{k, K}}$ \\
\midrule

\multirow{5}{*}{Cora}
& 0 & 133.77 & 692.13  \\
& 1 & 119.76 & 142.88  \\
& 2 & 58.68 & 52.51  \\
& 3 & 9.82 & 6.13  \\
& 4 & 1.77 & 0.95  \\
\midrule

\multirow{5}{*}{Citeseer}
& 0 & 75.51 & 318.60  \\
& 1 & 63.99 & 123.95  \\
& 2 & 33.46 & 52.59  \\
& 3 & 7.28 & 9.43  \\
& 4 & 1.31 & 1.33  \\
\midrule

\multirow{5}{*}{Pubmed}
& 0 & 255.93 & 949.40  \\
& 1 & 177.46 & 264.00  \\
& 2 & 88.62 & 114.61  \\
& 3 & 15.51 & 16.29  \\
& 4 & 2.58 & 1.57  \\
\midrule

\end{tabular}
\end{minipage}
\hfill
\begin{minipage}{0.48\textwidth}
\centering
\begin{tabular}{lcrr}
\toprule
\textbf{Dataset} & \textbf{$k$} & $\mu_{A_v^{k, K}}$ & $\sigma_{A_v^{k, K}}$ \\
\midrule

\multirow{5}{*}{wikics}
& 0 & 183287.37 & 604985.31  \\
& 1 & 166920.05 & 341429.12  \\
& 2 & 21782.68 & 26729.36  \\
& 3 & 3168.14 & 2919.32  \\
& 4 & 77.82 & 37.62  \\
\midrule

\multirow{5}{*}{ogbn-arxiv}
& 0 & 2.64 & 13.61  \\
& 1 & 58.85 & 129.91  \\
& 2 & 52.45 & 86.24  \\
& 3 & 13.46 & 14.85  \\
& 4 & 1.57 & 1.24  \\
\midrule

\multirow{5}{*}{amazon-computers}
& 0 & 98392.26 & 759180.59  \\
& 1 & 106878.17 & 208375.35  \\
& 2 & 28582.45 & 46461.81  \\
& 3 & 2148.60 & 2177.15  \\
& 4 & 63.91 & 41.57  \\
\midrule

% -------- ADD MORE DATASETS LIKE THIS --------
\multirow{5}{*}{amazon-photo}
& 0 & 55104.40 & 267931.84  \\
& 1 & 57924.18 & 105239.18  \\
& 2 & 17170.50 & 25492.49  \\
& 3 & 1529.20 & 1625.95  \\
& 4 & 29.61 & 20.24  \\
\midrule

\end{tabular}
\end{minipage}

\end{table}

Table \ref{impactStaticK} reports the mean and standard deviation of AIC values across different hop distances $k$ under a fixed GGNNF depth of $K=4$. The variation in mean AIC across hops indicates that different hop distances do not necessarily contribute equally, which is consistent with Theorem \ref{thm:Theorem1}. Moreover, the standard deviation for each hop $k$ shows that AIC can vary across nodes even when the hop distance $k$ and the number of GGNNF layers $K$ are fixed. This variation arises from differences in the local subgraph structures around the target nodes, as stated in Theorem \ref{thm:Theorem2}.

Additionally, Table \ref{table:impactVaryingK} reports the mean and standard deviation of AIC values under varying GGNNF depths $K$, while keeping the hop distance fixed at $k=2$. The increasing AIC values show that increasing the number of GGNNF layers increases the AIC associated with a specific hop of a node, which is consistent with Theorem \ref{thm:Theorem3}.

\begin{table}[t]
\centering
\footnotesize
\caption{Impact of varying GGNNF layers ($K$) on the mean and standard deviation of the AICs (with static layer $k = 2$)}
\label{table:impactVaryingK}
\begin{minipage}{0.48\textwidth}
\centering
\begin{tabular}{lcrr}
\toprule
\textbf{Dataset} & \textbf{$K$} & $\mu_{A_v^{k, K}}$ & $\sigma_{A_v^{k, K}}$ \\
\midrule

\multirow{5}{*}{Cora}
& 3 & 5.19 & 2.66  \\
& 4 & 58.68 & 52.51  \\
& 5 & 451.89 & 558.60  \\
\midrule

\multirow{5}{*}{Citeseer}
& 3 & 3.91 & 3.23  \\
& 4 & 33.46 & 52.59  \\
& 5 & 255.12 & 630.67  \\
\midrule

\multirow{5}{*}{Pubmed}
& 3 & 5.07 & 3.86  \\
& 4 & 88.62 & 114.61  \\
& 5 & 996.37 & 2112.09  \\
\midrule

\end{tabular}
\end{minipage}
\hfill
\begin{minipage}{0.48\textwidth}
\centering
\begin{tabular}{lcrr}
\toprule
\textbf{Dataset} & \textbf{$k$} & $\mu_{A_v^{k, K}}$ & $\sigma_{A_v^{k, K}}$ \\
\midrule

\multirow{5}{*}{wikics}
& 3 & 147.24 & 162.49  \\
& 4 & 21782.68 & 26729.36  \\
& 5 & 3003467.47 & 4189278.08  \\
\midrule
 
\multirow{5}{*}{ogbn-arxiv}
& 3 & 6.84 & 6.79  \\
& 4 & 52.45 & 86.24  \\
& 5 & 467.11 & 1002.29  \\
\midrule

\multirow{5}{*}{amazon-computers}
& 3 & 173.70 & 240.43  \\
& 4 & 28582.45 & 46461.81  \\
& 5 & 4229209.96 & 7818472.98  \\
\midrule

% -------- ADD MORE DATASETS LIKE THIS --------
\multirow{5}{*}{amazon-photo}
& 3 & 170.31 & 205.03  \\
& 4 & 17170.50 & 25492.49  \\
& 5 & 1733666.93 & 3096705.52  \\
\midrule

\end{tabular}
\end{minipage}

\end{table}

\vspace{-1mm}\subsection{Experimental Results}\vspace{-1mm}

We now present our comparative empirical evaluation on the Cora, Citeseer, Pubmed, Wiki-CS, ogbn-arxiv, Amazon-Computers, and Amazon-Photos datasets. We split the datasets into three subsets. The training set is created by randomly selecting 20 nodes per class. The remaining nodes are randomly divided into a validation set containing 500 nodes and a test set with the remaining nodes. We optimize the hyperparameters separately for each method, train each model for 600 epochs for every value of $K$, and report the best test accuracy observed across all epochs. All experiments are carried out on a machine equipped with an NVIDIA GeForce RTX 3090 GPU with 24 GB of VRAM, an AMD Ryzen 9 5950X 16-Core processor running at 4.9 GHz, and 98 GB RAM.

The results of our comparative empirical evaluation on the Cora, Citeseer, Pubmed, Wiki-CS, ogbn-arxiv, Amazon-Computers, and Amazon-Photos datasets are summarized in Figures~\ref{fig:coraClassificationResult}, \ref{fig:citeseerClassificationResult}, \ref{fig:pubmedClassificationResult}, \ref{fig:wikicsClassificationResult}, \ref{fig:ogbnarxivClassificationResult}, \ref{fig:amazoncomputersClassificationResult}, and \ref{fig:amazonphotoClassificationResult}, respectively. These figures illustrate how the node classification accuracy of each method changes as the number of GNN layers increases. To complement these plots with precise numerical values, detailed accuracy results for each dataset and method across all depth settings are provided in Tables~\ref{coraAccuracy}, \ref{citeseerAccuracy}, \ref{pubmedAccuracy}, \ref{wikicsAccuracy}, \ref{ogbnarxivAccuracy}, \ref{amazoncomputersAccuracy}, and \ref{amazonphotoAccuracy} in Appendix~\ref{appdx:detailAccuracy}.

Across all datasets, we observe a general trend. While all methods perform similarly with a small number of GNN layers, the baseline methods, namely GCN, GraphSAGE-mean, GraphSAGE-sum, and GAT, experience substantial drops in accuracy as the number of layers increases. In contrast, the proposed HGAT-mean and HGAT-sum variants show a much more gradual decrease in accuracy. This suggests that HGAT is more robust to increasing depth because it maintains more balanced hop-wise contributions and mitigates the $K$-skewed-traversal problem that affects conventional GGNNF architectures.

On the Cora dataset, shown in Figure~\ref{fig:coraClassificationResult}, GCN's accuracy drops by approximately 50\% on average after $15$ layers, whereas HGAT-mean maintains a smaller average drop of about 35\%, and HGAT-sum maintains consistently stable accuracy. Figure~\ref{fig:citeseerClassificationResult} shows that, on the Citeseer dataset, the baseline methods experience steep declines in accuracy after around $12$ layers. In contrast, HGAT-mean maintains a steadier and more gradual decrease while preserving higher classification accuracy than the baseline methods. HGAT-sum also maintains higher accuracy than the baseline methods, although its performance remains lower than HGAT-mean in this dataset. As shown in Figure~\ref{fig:pubmedClassificationResult}, the Pubmed dataset follows the same pattern: the baseline methods deteriorate sharply after around $10$ layers, whereas HGAT-mean maintains higher accuracy than the baselines, and HGAT-sum preserves relatively steady accuracy even after around $10$ layers.

Similarly, Figure~\ref{fig:wikicsClassificationResult} demonstrates that, on the Wiki-CS dataset, the baseline methods suffer substantial degradation in node classification accuracy as the number of layers increases. In particular, GCN, GraphSAGE-mean, and GraphSAGE-sum rapidly decline under deeper stacking, while HGAT-mean and HGAT-sum maintain comparatively stable performance across increasing depths. HGAT-sum, in particular, preserves highly consistent accuracy throughout the full range of layers. A similar trend is observed on the ogbn-arxiv dataset, as shown in Figure~\ref{fig:ogbnarxivClassificationResult}.\footnote{We attempted to evaluate GAT on the ogbn-arxiv dataset under the same experimental settings used for the other models. However, the PyTorch Geometric implementation of GAT exceeded the available GPU memory (24 GB), resulting in CUDA out-of-memory errors. Consequently, GAT is omitted from the ogbn-arxiv comparisons.} The baseline methods experience severe accuracy deterioration with increasing depth, especially beyond approximately $8$--$10$ layers. In contrast, both HGAT variants maintain significantly more stable performance, with HGAT-sum exhibiting the most consistent behavior across deeper architectures. This demonstrates that HGAT remains effective even on large-scale citation networks, where deeper message passing typically amplifies skewed aggregation and representation degradation.

For the Amazon-Computers dataset, shown in Figure~\ref{fig:amazoncomputersClassificationResult}, the baseline methods again show unstable behavior and sharp accuracy drops as the number of layers increases. Although performance fluctuations appear across all methods, HGAT-mean and HGAT-sum consistently preserve higher and more stable accuracy compared with the traditional GNN architectures. In particular, HGAT-sum maintains remarkably steady performance even in deeper settings. Finally, Figure~\ref{fig:amazonphotoClassificationResult} shows that the Amazon-Photos dataset follows the same overall pattern. While GCN and the GraphSAGE variants experience significant degradation after deeper stacking, HGAT-mean and especially HGAT-sum maintain substantially more stable classification accuracy across increasing numbers of layers.

\begin{figure}[htb]
  \centering
  \vspace{-2mm}
  \footnotesize
  \hspace{8pt}
      \resizebox{0.85\textwidth}{!}{\input{Images/combined_legend.pgf}}
  \begin{subfigure}[b]{0.32\textwidth}
      \resizebox{\textwidth}{!}{\input{Images/cora__epoch_600__0to30__PhD.pgf}}
      \caption{\footnotesize Node classification accuracy for different methods in Cora.}
      \label{fig:coraClassificationResult}
  \end{subfigure}
  \begin{subfigure}[b]{0.32\textwidth}
    \resizebox{\textwidth}{!}{\input{Images/citeseer__epoch_600__0to30__PhD.pgf}}
    \caption{\footnotesize Node classification accuracy for different methods in Citeseer.}
    \label{fig:citeseerClassificationResult}
  \end{subfigure}
  \begin{subfigure}[b]{0.32\textwidth}
    \resizebox{\textwidth}{!}{\input{Images/pubmed__epoch_600__0to30__PhD.pgf}}
    \caption{\footnotesize Node classification accuracy for different methods in Pubmed.}
    \label{fig:pubmedClassificationResult}
  \end{subfigure}
  \begin{subfigure}[b]{0.32\textwidth}
    \resizebox{\textwidth}{!}{\input{Images/wikics__epoch_600__0to30__PhD.pgf}}
    \caption{\footnotesize Node classification accuracy for different methods in WikiCS.}
    \label{fig:wikicsClassificationResult}
  \end{subfigure}
  \begin{subfigure}[b]{0.32\textwidth}
    \resizebox{\textwidth}{!}{\input{Images/ogbn-arxiv__epoch_600__0to30__PhD.pgf}}
    \caption{\footnotesize Node classification accuracy for different methods in ogbn-arxiv.}
    \label{fig:ogbnarxivClassificationResult}
  \end{subfigure}
  \begin{subfigure}[b]{0.32\textwidth}
    \resizebox{\textwidth}{!}{\input{Images/amazon-computers__epoch_600__0to30__PhD.pgf}}
    \caption{\footnotesize Node classification accuracy for different methods in amazon-computers.}
    \label{fig:amazoncomputersClassificationResult}
  \end{subfigure}
  \begin{subfigure}[b]{0.32\textwidth}
    \resizebox{\textwidth}{!}{\input{Images/amazon-photo__epoch_600__0to30__PhD.pgf}}
    \caption{\footnotesize Node classification accuracy for different methods in amazon-photo.}
    \label{fig:amazonphotoClassificationResult}
  \end{subfigure}
%  \Description{Comparison of node classification accuracy for different methods in Cora.}
    \caption{Node classification accuracy for different methods in Cora, Citeseer, Pubmed, WikiCS, ogbn-arxiv, amazon-computers, and amazon-photo datasets.}
\end{figure}

\begin{figure}[ht]
  \centering
  \vspace{-2mm}
  \footnotesize
  \hspace{8pt}
  \resizebox{0.25\textwidth}{!}{\input{Images/Ablation/HGAT_SUM/combined_legend.pgf}}

  \begin{subfigure}[b]{0.31\textwidth}
      \resizebox{\textwidth}{!}{\input{Images/Ablation/HGAT_SUM/cora__epoch_600__0to30__PhD__HGAT_sum.pgf}}
      \caption{Node classification accuracy for HGAT-Phase 1 vs. HGAT-Phase 1+Phase 2 in Cora.}
      \label{fig:ablation_sum_cora}
  \end{subfigure}
  \begin{subfigure}[b]{0.31\textwidth}
    \resizebox{\textwidth}{!}{\input{Images/Ablation/HGAT_SUM/citeseer__epoch_600__0to30__PhD__HGAT_sum.pgf}}
    \caption{Node classification accuracy for HGAT-Phase 1 vs. HGAT-Phase 1+Phase 2 in Citeseer.}
    \label{fig:ablation_sum_citeseer}
  \end{subfigure}
  \begin{subfigure}[b]{0.31\textwidth}
    \resizebox{\textwidth}{!}{\input{Images/Ablation/HGAT_SUM/pubmed__epoch_600__0to30__PhD__HGAT_sum.pgf}}
    \caption{Node classification accuracy for HGAT-Phase 1 vs. HGAT-Phase 1+Phase 2 in Pubmed.}
    \label{fig:ablation_sum_pubmed}
  \end{subfigure}
  \begin{subfigure}[b]{0.31\textwidth}
    \resizebox{\textwidth}{!}{\input{Images/Ablation/HGAT_SUM/wikics__epoch_600__0to30__PhD__HGAT_sum.pgf}}
    \caption{Node classification accuracy for HGAT-Phase 1 vs. HGAT-Phase 1+Phase 2 in WikiCS.}
    \label{fig:ablation_sum_wikics}
  \end{subfigure}
  \begin{subfigure}[b]{0.31\textwidth}
    \resizebox{\textwidth}{!}{\input{Images/Ablation/HGAT_SUM/ogbn-arxiv__epoch_600__0to30__PhD__HGAT_sum.pgf}}
    \caption{Node classification accuracy for HGAT-Phase 1 vs. HGAT-Phase 1+Phase 2 in ogbn-arxiv.}
    \label{fig:ablation_sum_ogbnarxiv}
  \end{subfigure}
  \begin{subfigure}[b]{0.31\textwidth}
    \resizebox{\textwidth}{!}{\input{Images/Ablation/HGAT_SUM/amazon-computers__epoch_600__0to30__PhD__HGAT_sum.pgf}}
    \caption{Node classification accuracy for HGAT-Phase 1 vs. HGAT-Phase 1+Phase 2 in Amazon Computers.}
    \label{fig:ablation_sum_amazoncomputers}
  \end{subfigure}
  \begin{subfigure}[b]{0.31\textwidth}
    \resizebox{\textwidth}{!}{\input{Images/Ablation/HGAT_SUM/amazon-photo__epoch_600__0to30__PhD__HGAT_sum.pgf}}
    \caption{Node classification accuracy for HGAT-Phase 1 vs. HGAT-Phase 1+Phase 2 in Amazon Photo.}
    \label{fig:ablation_sum_amazonphoto}
  \end{subfigure}
  \caption{Ablation study: node classification accuracy of HGAT-sum across all datasets, comparing Phase 1 alone against Phase 1 + Phase 2.}
  \label{fig:ablation_sum}
\end{figure}

% ── HGAT MEAN ───────────────────────────────────────────────────────────────
\begin{figure}[ht]
  \centering
  \vspace{-2mm}
  \footnotesize
  \resizebox{0.25\textwidth}{!}{\input{Images/Ablation/HGAT_MEAN/combined_legend.pgf}}

  \begin{subfigure}[b]{0.31\textwidth}
      \resizebox{\textwidth}{!}{\input{Images/Ablation/HGAT_MEAN/cora__epoch_600__0to30__PhD__HGAT_mean.pgf}}
      \caption{Node classification accuracy for HGAT-Phase 1 vs. HGAT-Phase 1+Phase 2 in Cora.}
      \label{fig:ablation_mean_cora}
  \end{subfigure}
  \begin{subfigure}[b]{0.31\textwidth}
    \resizebox{\textwidth}{!}{\input{Images/Ablation/HGAT_MEAN/citeseer__epoch_600__0to30__PhD__HGAT_mean.pgf}}
    \caption{Node classification accuracy for HGAT-Phase 1 vs. HGAT-Phase 1+Phase 2 in Citeseer.}
    \label{fig:ablation_mean_citeseer}
  \end{subfigure}
  \begin{subfigure}[b]{0.31\textwidth}
    \resizebox{\textwidth}{!}{\input{Images/Ablation/HGAT_MEAN/pubmed__epoch_600__0to30__PhD__HGAT_mean.pgf}}
    \caption{Node classification accuracy for HGAT-Phase 1 vs. HGAT-Phase 1+Phase 2 in Pubmed.}
    \label{fig:ablation_mean_pubmed}
  \end{subfigure}
  \begin{subfigure}[b]{0.31\textwidth}
    \resizebox{\textwidth}{!}{\input{Images/Ablation/HGAT_MEAN/wikics__epoch_600__0to30__PhD__HGAT_mean.pgf}}
    \caption{Node classification accuracy for HGAT-Phase 1 vs. HGAT-Phase 1+Phase 2 in WikiCS.}
    \label{fig:ablation_mean_wikics}
  \end{subfigure}
  \begin{subfigure}[b]{0.31\textwidth}
    \resizebox{\textwidth}{!}{\input{Images/Ablation/HGAT_MEAN/ogbn-arxiv__epoch_600__0to30__PhD__HGAT_mean.pgf}}
    \caption{Node classification accuracy for HGAT-Phase 1 vs. HGAT-Phase 1+Phase 2 in ogbn-arxiv.}
    \label{fig:ablation_mean_ogbnarxiv}
  \end{subfigure}
  \begin{subfigure}[b]{0.31\textwidth}
    \resizebox{\textwidth}{!}{\input{Images/Ablation/HGAT_MEAN/amazon-computers__epoch_600__0to30__PhD__HGAT_mean.pgf}}
    \caption{Node classification accuracy for HGAT-Phase 1 vs. HGAT-Phase 1+Phase 2 in Amazon Computers.}
    \label{fig:ablation_mean_amazoncomputers}
  \end{subfigure}
  \begin{subfigure}[b]{0.31\textwidth}
    \resizebox{\textwidth}{!}{\input{Images/Ablation/HGAT_MEAN/amazon-photo__epoch_600__0to30__PhD__HGAT_mean.pgf}}
    \caption{Node classification accuracy for HGAT-Phase 1 vs. HGAT-Phase 1+Phase 2 in Amazon Photo.}
    \label{fig:ablation_mean_amazonphoto}
  \end{subfigure}
  \caption{Ablation study: node classification accuracy of HGAT-mean across all datasets, comparing Phase 1 alone against Phase 1 + Phase 2.}
  \label{fig:ablation_mean}
\end{figure}
%\vspace{-3mm}
Notably, HGAT performs substantially better than the baseline methods. Its slight decrease in accuracy as the number of layers increases can be attributed to the well-known challenges of deep GGNNF architectures, particularly over-smoothing and over-squashing, which are also present in the baseline methods. However, the decline observed in HGAT is much less pronounced than that of the existing architectures.

In contrast, the sharper performance degradation of the baseline methods is further intensified by the proposed $K$-skewed-traversal problem, which arises in deep GGNNF architectures. This problem causes uneven prioritization of nodes from different hop distances, leading to inefficient learning from multi-hop neighborhoods. As the number of layers increases, this imbalance becomes more severe and contributes to the observed degradation in classification performance. HGAT mitigates the $K$-skewed-traversal problem by first constructing hop-wise summaries through Uniform Aggregation Across Hops and then applying the Hop-wise Attention Mechanism to adaptively balance the contributions of different hop distances. Although over-smoothing and over-squashing may still affect very deep architectures, HGAT reduces the additional degradation caused by skewed traversal. 

These results demonstrate the robustness of HGAT in deep GGNNF settings. By maintaining a more balanced integration of information across hop distances, HGAT achieves superior node classification performance across multiple datasets.

\subsection{Ablation Study}\label{sec:ablation}

% We know both HGAT variation HGAT-sum and HGAT-mean come with two phases, Uniform Aggregation Across Hops (Phase 1) Hop-wise Attention Mechanism (Phase 2). Two understand the contribution of both phases we devise an ablation study. First one deals with Uniform Aggregation Across Hops (Phase 1) (HGAT-Phase 1) and second one deals with both Uniform Aggregation Across Hops (Phase 1) and Hop-wise Attention Mechanism (Phase 2) (HGAT-Phase 1+Phase 2), because Phase 2 operates on top of the uniformly aggregated outputs of Phase 1, it cannot function independently. Therefore, we can argue that HGAT is atomic on the two phases: Phase 1 and Phase 2.
We now conduct an ablation study to evaluate the contribution of the two main components of HGAT. Both HGAT variants, HGAT-sum and HGAT-mean, consist of two sequential components: Uniform Aggregation Across Hops (Phase~1) and the Hop-wise Attention Mechanism (Phase~2), as described in Section~\ref{sec:HGAT}. It is important to note that the Hop-wise Attention Mechanism operates on the hop-specific summaries generated by Uniform Aggregation Across Hops. Consequently, Phase~2 cannot function independently without the outputs produced in Phase~1. HGAT is therefore naturally structured as a two-stage architecture: Phase~1 first removes the unintended $K$-skewed-traversal bias by ensuring balanced hop-wise integration, and Phase~2 then learns task-adaptive importance weights over the balanced hop representations. For the ablation analysis, we consider two configurations corresponding to these components: \begin{enumerate*}[label=(\roman*)]
    \item HGAT-Phase 1, which applies only Uniform Aggregation Across Hops (Phase 1), and
    \item HGAT-Phase 1+Phase 2, which applies both Uniform Aggregation Across Hops (Phase 1) and the Hop-wise Attention Mechanism (Phase\:2).
\end{enumerate*}

Figures \ref{fig:ablation_sum} and \ref{fig:ablation_mean} present the ablation results for HGAT-sum and HGAT-mean across the seven benchmark datasets. The results show that HGAT-Phase 1 already achieves competitive performance by mitigating the $K$-skewed-traversal problem through uniform hop aggregation. Incorporating the Hop-wise Attention Mechanism in HGAT-Phase 1+Phase 2 further improves performance across most datasets, demonstrating that balanced hop integration is important, but that adaptively learning the relative importance of different hop distances provides additional representational benefits.

These results support the central design principle of HGAT: hop distances should not receive unequal importance due to unintended structural biases in the aggregation process. Instead, once hop-wise representations are constructed in a balanced manner, their contributions should be learned according to their relevance to the downstream task.

\section{Conclusions and Future Work}\label{sec:colclusion}
In this work, we identify a new problem inherent in traditional Graph Neural Networks (GNNs), named the $K$-skewed-traversal problem, and introduce the Hop-wise Graph Attention Network (HGAT) algorithm to address it. Through experiments on benchmark datasets, HGAT demonstrates significant improvements in node classification accuracy in deep GNN architectures by mitigating the skewed priority given to different hop neighbors. The introduction of the hop-wise attention mechanism ensures adaptive integration of information from various hop distances, allowing HGAT to maintain high performance as the network depth increases. These results highlight the potential of HGAT to enhance the effectiveness of GNNs in real-world applications, particularly in scenarios requiring deep architectures.

In the future, we would like to explore the adaptation of HGAT to other graph learning tasks, such as edge prediction, link prediction, and graph classification. We also want to explore whether HGAT can be extended to larger and more complex graph structures, e.g., heterogeneous graphs. In general, the advances presented in this paper contribute to the ongoing development of robust and scalable GNN models, paving the way for their broader application across various fields.

%Future research could explore the application of HGAT to larger and more complex graph structures, as well as its adaptation to other tasks within graph learning. Moreover, further investigation into other issues that may arise with increasing GNN depth and their potential solutions would be valuable.

%\newpage

\appendix
\section{Graph Examples Illustrating the K-skewed-traversal Problem}\label{appdx:exampleGraphs}
%Additional to \ref{subfig:linearGraph} and \ref{subfig:linearGraphAddedOneNode}, we show different types of graph to show the validity of the K-skewed-traversal problem. When generating a node's representation, if the user defines the depth $K$, each node’s sub-graph with radius $K$ is processed. These sub-graphs can differ in shape and structure, depending on the node’s position and neighborhood in the graph as depicted in Figure \ref{appFig:zoomIn}. Figure \ref{appFig:exampleGraphs} illustrate how individual nodes contribute to a target node's representation in deterministic GGNNF, highlighting the K-skewed-traversal problem. Same analysis and visualization will be for randomized GGNNF too.

%When generating node representations, if the user defines the depth $K$, each node’s $K$-hop sub-graph is processed. These sub-graphs can vary significantly in shape and structure depending on the graph topology. The following figures illustrate how individual nodes contribute to a target node's representation, thereby visualizing the \emph{K-skewed-traversal} problem.

%While processing every node for generating its representation, if user define the depth $K$, every node's sub-graph with radius $K$ will be processed. the subgrah can be of different shape. The sub-graph can be of different structure. The following figure shows the individual nodes contribution on generating target node's representation, manifesting the k-skewed-traversal problem.

\begin{figure}[htb]
    \centering
    \footnotesize
    \includegraphics[scale=.8]{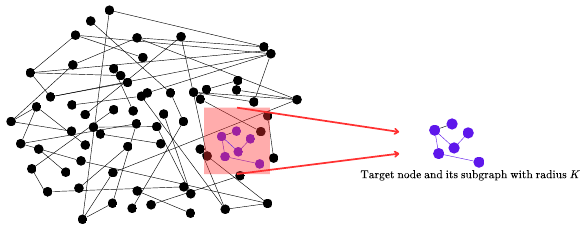}
      \caption{GGNNF computes each node’s representation using its surrounding sub-graph, centered on the target node and extending up to radius $K$. Thus it encounters different sub-graph for different nodes.}
    \label{appFig:zoomIn}
    %\Description{HGAT creates separate summaries of a node's every neighboring hops, including the node itself, and integrates these summaries to generate node representations.}
\end{figure}

In addition to Figures \ref{subfig:linearGraph} and \ref{subfig:linearGraphAddedOneNode}, we present a range of additional graph examples to further illustrate the K-skewed-traversal problem. When generating a node’s representation, GGNNF processes a subgraph centered on the node, with radius defined by the depth $K$. These $K$-radius subgraphs can vary significantly in structure and shape depending on the target node’s location and neighborhood within the overall graph. Figure \ref{appFig:zoomIn} illustrates how GGNNF computes each node’s representation from its surrounding sub-graph (centered at the target node) up to radius $K$. This results in different sub-graphs for different nodes, depending on their neighborhoods.

\begin{figure}[htb]
  \centering
  \footnotesize
  \includegraphics[width=0.35\textwidth]{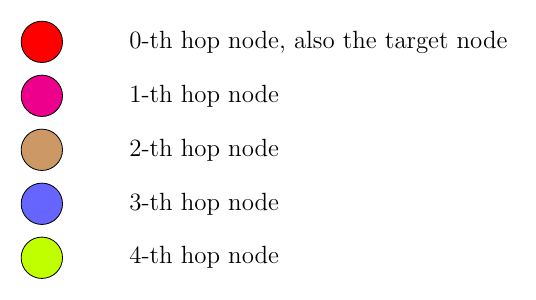}
  \begin{subfigure}[b]{\textwidth}
    \centering
    \includegraphics[width=0.36\textwidth]{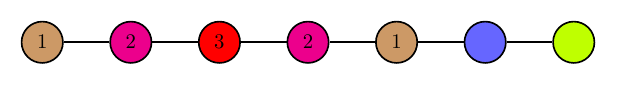}
    \includegraphics[width=0.36\textwidth]{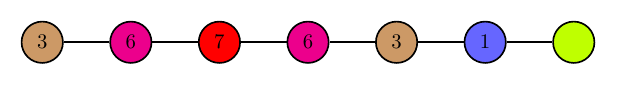}
    \caption{Both examples show the disparity of contribution of different nodes validating Theorem \ref{thm:Theorem1}. Additionally, comparing left one with right one shows contribution is increased as the number of layers increased from $K=2$ to $K=3$, validating Theorem \ref{thm:Theorem3}.}
  \end{subfigure}

  \begin{subfigure}[b]{\textwidth}
    \centering
    \includegraphics[width=0.36\textwidth]{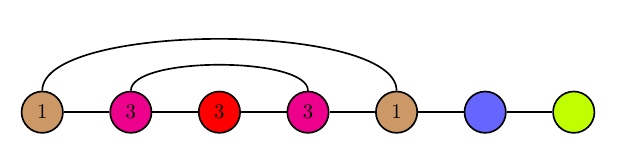}
    \includegraphics[width=0.36\textwidth]{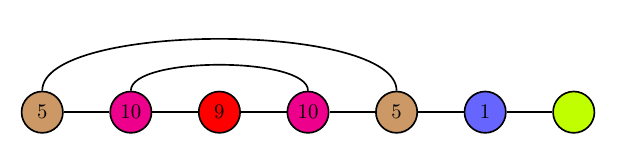}
    \caption{Both examples show the disparity of contribution of different nodes validating Theorem \ref{thm:Theorem1}. Additionally, comparing left one with right one shows contribution is increased as the number of layers increased from $K=2$ to $K=3$, validating Theorem \ref{thm:Theorem3}. Furthermore, in $K=3$, hop 1 is contributing more than hop 0, which is different from previous three graphs.}
  \end{subfigure}

  \begin{subfigure}[b]{\textwidth}
    \centering
    \includegraphics[width=0.16\textwidth]{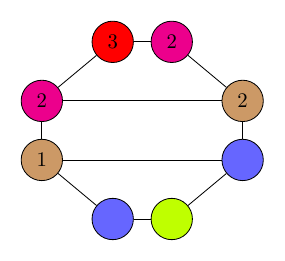}
    \includegraphics[width=0.16\textwidth]{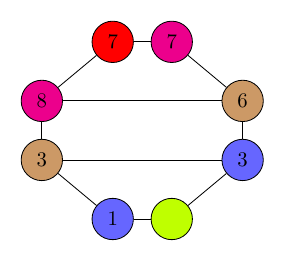}
    \caption{Both examples show the disparity of contribution of different nodes validating Theorem \ref{thm:Theorem1}. Additionally, comparing left one with right one shows contribution is increased as the number of layers increased from $K=2$ to $K=3$, validating Theorem \ref{thm:Theorem3}. Furthermore, in $K=3$, hop 1 is contributing more than hop 0, which is different from previous three graphs.}
  \end{subfigure}

  \begin{subfigure}[b]{\textwidth}
    \centering
    \includegraphics[width=0.16\textwidth]{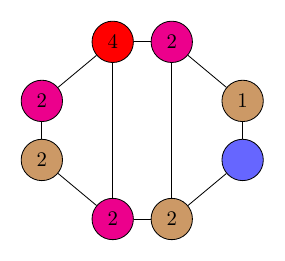}
    \includegraphics[width=0.16\textwidth]{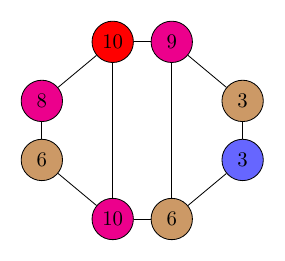}
    \caption{Both examples show the disparity of contribution of different nodes validating Theorem \ref{thm:Theorem1}. Additionally, comparing left one with right one shows contribution is increased as the number of layers increased from $K=2$ to $K=3$, validating Theorem \ref{thm:Theorem3}.}
  \end{subfigure}
  \caption{Left one showing individual node's contribution on generating target node's representation for $K=2$, right one for $K=3$ for the same sub-graph. These comparison shows the validity of K-skewed-traversal.}
  \label{appFig:exampleGraphs}
\end{figure}
Figure \ref{appFig:exampleGraphs} illustrates, for deterministic GGNNF, how nodes at different hop distances contribute to a target node’s representation, making the skew visually apparent. The same type of analysis and visualization applies to randomized GGNNF as well. The figure compares node contributions for $K=2$ (left) and $K=3$ (right) using the same sub-graph. Across all examples, we observe uneven contributions from different hop distances, confirming Theorem \ref{thm:Theorem1}. Increasing $K$ increases contributions from multiple hops, confirming Theorem \ref{thm:Theorem3}. Additionally, the contribution of each node varies with changes in the subgraph structure, aligning with the claim in Theorem~\ref{thm:Theorem2}. These examples demonstrate that the K-skewed-traversal problem occurs across a variety of graph topologies, and that its severity can change with both the number of layers $K$ and the node’s local sub-graph structure.

\section{Detailed Results}\label{appdx:detailAccuracy}

To complement the plots in Figures \ref{fig:coraClassificationResult}, \ref{fig:citeseerClassificationResult}, \ref{fig:pubmedClassificationResult}, \ref{fig:wikicsClassificationResult}, \ref{fig:ogbnarxivClassificationResult}, \ref{fig:amazoncomputersClassificationResult}, and \ref{fig:amazonphotoClassificationResult}, we provide full numerical accuracy values for each dataset and method across different layer depths ($K$) in Tables  \ref{coraAccuracy}, \ref{citeseerAccuracy}, \ref{pubmedAccuracy}, \ref{wikicsAccuracy}, \ref{ogbnarxivAccuracy}, \ref{amazoncomputersAccuracy}, \ref{amazonphotoAccuracy}.

\begin{table}[ht]
\centering
\caption{Node classification accuracy (\%) of HGAT-mean, HGAT-sum, GCN, GraphSAGE-mean, GraphSAGE-sum and GAT on the Cora dataset across different numbers of layers ($K$). \textit{Note: Bold values indicate the best performance at each depth ($K$).}}
\label{coraAccuracy}
\begin{tabular}{c|cccccc}
\hline
Layers & HGAT-mean & HGAT-sum & GCN & GraphSAGE-mean & GraphSAGE-sum & GAT \\ \hline
%0 & 0.573 & 0.576 & \textbf{0.734} & 0.684 & 0.698 & 0.692 \\
1 & 0.700 & 0.721 & \textbf{0.734} & 0.683 & 0.698 & 0.688 \\
2 & 0.672 & 0.759 & \textbf{0.777} & 0.730 & 0.704 & 0.494 \\
3 & 0.623 & \textbf{0.767} & 0.758 & 0.741 & 0.362 & 0.425 \\
4 & 0.631 & \textbf{0.768} & 0.764 & 0.545 & 0.311 & 0.185 \\
5 & 0.637 & \textbf{0.778} & 0.756 & 0.382 & 0.177 & 0.311 \\
6 & 0.624 & \textbf{0.774} & 0.684 & 0.559 & 0.296 & 0.174 \\
7 & 0.648 & \textbf{0.770} & 0.669 & 0.372 & 0.435 & 0.269 \\
8 & 0.618 & \textbf{0.777} & 0.485 & 0.572 & 0.302 & 0.186 \\
9 & 0.613 & \textbf{0.780} & 0.583 & 0.487 & 0.385 & 0.194 \\
10 & 0.641 & \textbf{0.770} & 0.597 & 0.515 & 0.265 & 0.311 \\
11 & 0.622 & \textbf{0.765} & 0.619 & 0.311 & 0.285 & 0.170 \\
12 & 0.623 & \textbf{0.667} & 0.412 & 0.311 & 0.333 & 0.311 \\
13 & 0.621 & 0.571 & \textbf{0.627} & 0.311 & 0.161 & 0.128 \\
14 & \textbf{0.629} & 0.496 & 0.189 & 0.311 & 0.181 & 0.311 \\
15 & \textbf{0.624} & 0.483 & 0.306 & 0.311 & 0.221 & 0.311 \\
16 & \textbf{0.615} & 0.460 & 0.221 & 0.311 & 0.294 & 0.177 \\
17 & \textbf{0.626} & 0.461 & 0.175 & 0.159 & 0.269 & 0.311 \\
18 & \textbf{0.620} & 0.446 & 0.316 & 0.311 & 0.204 & 0.195 \\
19 & \textbf{0.631} & 0.442 & 0.225 & 0.311 & 0.233 & 0.311 \\
20 & \textbf{0.619} & 0.441 & 0.251 & 0.311 & 0.334 & 0.311 \\
21 & \textbf{0.624} & 0.437 & 0.239 & 0.311 & 0.284 & 0.311 \\
22 & \textbf{0.618} & 0.436 & 0.288 & 0.311 & 0.289 & 0.198 \\
23 & \textbf{0.628} & 0.434 & 0.270 & 0.311 & 0.183 & 0.199 \\
24 & \textbf{0.631} & 0.434 & 0.169 & 0.311 & 0.383 & 0.198 \\
25 & \textbf{0.624} & 0.434 & 0.179 & 0.159 & 0.192 & 0.125 \\
26 & \textbf{0.636} & 0.433 & 0.182 & 0.311 & 0.342 & 0.311 \\
27 & \textbf{0.626} & 0.432 & 0.177 & 0.311 & 0.340 & 0.311 \\
28 & \textbf{0.623} & 0.429 & 0.183 & 0.311 & 0.285 & 0.183 \\
29 & \textbf{0.644} & 0.433 & 0.168 & 0.158 & 0.173 & 0.311 \\
30 & \textbf{0.622} & 0.430 & 0.309 & 0.125 & 0.220 & 0.311 \\
\hline
\end{tabular}
\end{table}

\begin{table}[ht]
\centering
\caption{Node classification accuracy (\%) of HGAT-mean, HGAT-sum, GCN, GraphSAGE-mean, GraphSAGE-sum and GAT on the Citeseer dataset across different numbers of layers ($K$). \textit{Note: Bold values indicate the best performance at each depth ($K$).}}
\label{citeseerAccuracy}
\begin{tabular}{c|cccccc}
\hline
Layers & HGAT-mean & HGAT-sum & GCN & GraphSAGE-mean & GraphSAGE-sum & GAT \\ \hline
%0 & 0.576 & 0.585 & \textbf{0.656} & 0.645 & 0.611 & 0.620 \\
1 & 0.610 & \textbf{0.670} & 0.656 & 0.645 & 0.613 & 0.617 \\
2 & 0.595 & \textbf{0.688} & 0.670 & 0.632 & 0.523 & 0.539 \\
3 & 0.563 & \textbf{0.705} & 0.638 & 0.562 & 0.441 & 0.358 \\
4 & 0.546 & \textbf{0.690} & 0.525 & 0.562 & 0.229 & 0.287 \\
5 & 0.550 & \textbf{0.688} & 0.618 & 0.499 & 0.379 & 0.248 \\
6 & 0.538 & \textbf{0.676} & 0.591 & 0.223 & 0.260 & 0.216 \\
7 & 0.526 & \textbf{0.669} & 0.438 & 0.310 & 0.348 & 0.262 \\
8 & 0.529 & \textbf{0.669} & 0.436 & 0.496 & 0.242 & 0.248 \\
9 & 0.525 & \textbf{0.662} & 0.519 & 0.363 & 0.301 & 0.249 \\
10 & 0.516 & \textbf{0.649} & 0.416 & 0.285 & 0.297 & 0.261 \\
11 & 0.502 & \textbf{0.642} & 0.234 & 0.319 & 0.345 & 0.248 \\
12 & 0.494 & \textbf{0.639} & 0.252 & 0.211 & 0.242 & 0.264 \\
13 & 0.491 & \textbf{0.632} & 0.235 & 0.210 & 0.314 & 0.262 \\
14 & 0.479 & \textbf{0.632} & 0.485 & 0.211 & 0.293 & 0.249 \\
15 & 0.487 & \textbf{0.621} & 0.251 & 0.210 & 0.303 & 0.209 \\
16 & 0.480 & \textbf{0.622} & 0.225 & 0.210 & 0.283 & 0.253 \\
17 & 0.467 & \textbf{0.626} & 0.408 & 0.212 & 0.276 & 0.263 \\
18 & 0.471 & \textbf{0.625} & 0.250 & 0.210 & 0.306 & 0.251 \\
19 & 0.469 & \textbf{0.628} & 0.243 & 0.216 & 0.330 & 0.246 \\
20 & 0.475 & \textbf{0.584} & 0.250 & 0.211 & 0.262 & 0.248 \\
21 & 0.469 & \textbf{0.582} & 0.226 & 0.216 & 0.248 & 0.261 \\
22 & 0.467 & \textbf{0.574} & 0.285 & 0.216 & 0.280 & 0.248 \\
23 & 0.477 & \textbf{0.563} & 0.264 & 0.211 & 0.216 & 0.243 \\
24 & 0.485 & \textbf{0.552} & 0.238 & 0.210 & 0.297 & 0.246 \\
25 & 0.477 & \textbf{0.540} & 0.256 & 0.210 & 0.259 & 0.245 \\
26 & 0.471 & \textbf{0.535} & 0.249 & 0.211 & 0.264 & 0.248 \\
27 & 0.477 & \textbf{0.526} & 0.257 & 0.212 & 0.320 & 0.246 \\
28 & 0.471 & \textbf{0.529} & 0.248 & 0.210 & 0.294 & 0.247 \\
29 & 0.475 & \textbf{0.522} & 0.232 & 0.216 & 0.345 & 0.248 \\
30 & 0.472 & \textbf{0.516} & 0.268 & 0.212 & 0.272 & 0.264 \\
\hline
\end{tabular}
\end{table}

\begin{table}[ht]
\centering
\caption{Node classification accuracy (\%) of HGAT-mean, HGAT-sum, GCN, GraphSAGE-mean, GraphSAGE-sum and GAT on the Pubmed dataset across different numbers of layers ($K$). \textit{Note: Bold values indicate the best performance at each depth ($K$).}}
\label{pubmedAccuracy}
\begin{tabular}{c|cccccc}
\hline
Layers & HGAT-mean & HGAT-sum & GCN & GraphSAGE-mean & GraphSAGE-sum & GAT \\ \hline
%0 & 0.478 & 0.438 & \textbf{0.769} & 0.756 & 0.729 & 0.676 \\
1 & 0.542 & 0.578 & \textbf{0.769} & 0.756 & 0.728 & 0.666 \\
2 & 0.668 & 0.715 & \textbf{0.801} & 0.778 & 0.729 & 0.468 \\
3 & 0.662 & 0.741 & \textbf{0.773} & 0.619 & 0.719 & 0.404 \\
4 & 0.668 & \textbf{0.759} & 0.667 & 0.400 & 0.645 & 0.400 \\
5 & 0.679 & \textbf{0.772} & 0.730 & 0.428 & 0.400 & 0.400 \\
6 & 0.662 & \textbf{0.732} & 0.652 & 0.600 & 0.500 & 0.400 \\
7 & 0.647 & \textbf{0.745} & 0.400 & 0.400 & 0.393 & 0.400 \\
8 & 0.652 & \textbf{0.763} & 0.394 & 0.662 & 0.413 & 0.404 \\
9 & 0.671 & \textbf{0.754} & 0.402 & 0.400 & 0.405 & 0.400 \\
10 & 0.670 & \textbf{0.757} & 0.400 & 0.400 & 0.394 & 0.404 \\
11 & 0.672 & \textbf{0.735} & 0.401 & 0.400 & 0.406 & 0.400 \\
12 & 0.676 & \textbf{0.711} & 0.384 & 0.400 & 0.418 & 0.404 \\
13 & \textbf{0.682} & 0.621 & 0.400 & 0.400 & 0.420 & 0.400 \\
14 & \textbf{0.670} & 0.593 & 0.424 & 0.400 & 0.405 & 0.400 \\
15 & \textbf{0.683} & 0.534 & 0.400 & 0.400 & 0.400 & 0.400 \\
16 & \textbf{0.678} & 0.539 & 0.400 & 0.400 & 0.409 & 0.400 \\
17 & \textbf{0.676} & 0.508 & 0.400 & 0.400 & 0.413 & 0.400 \\
18 & \textbf{0.664} & 0.550 & 0.400 & 0.400 & 0.400 & 0.404 \\
19 & \textbf{0.670} & 0.497 & 0.418 & 0.400 & 0.400 & 0.405 \\
20 & \textbf{0.678} & 0.536 & 0.400 & 0.400 & 0.394 & 0.400 \\
21 & \textbf{0.681} & 0.499 & 0.400 & 0.400 & 0.400 & 0.403 \\
22 & \textbf{0.669} & 0.532 & 0.400 & 0.400 & 0.401 & 0.400 \\
23 & \textbf{0.686} & 0.507 & 0.400 & 0.400 & 0.400 & 0.400 \\
24 & \textbf{0.678} & 0.496 & 0.400 & 0.400 & 0.401 & 0.400 \\
25 & \textbf{0.667} & 0.547 & 0.400 & 0.400 & 0.435 & 0.404 \\
26 & \textbf{0.672} & 0.499 & 0.400 & 0.400 & 0.401 & 0.404 \\
27 & \textbf{0.680} & 0.496 & 0.400 & 0.400 & 0.400 & 0.400 \\
28 & \textbf{0.692} & 0.496 & 0.400 & 0.400 & 0.400 & 0.400 \\
29 & \textbf{0.671} & 0.488 & 0.400 & 0.400 & 0.400 & 0.400 \\
30 & \textbf{0.673} & 0.492 & 0.400 & 0.400 & 0.420 & 0.400 \\
\hline
\end{tabular}
\end{table}

\begin{table}[ht]
\centering
\caption{Node classification accuracy (\%) of HGAT-mean, HGAT-sum, GCN, GraphSAGE-mean, GraphSAGE-sum and GAT on the Wiki-CS dataset across different numbers of layers ($K$). \textit{Note: Bold values indicate the best performance at each depth ($K$).}}
\label{wikicsAccuracy}
\begin{tabular}{c|cccccc}
\hline
Layers & HGAT-mean & HGAT-sum & GCN & GraphSAGE-mean & GraphSAGE-sum & GAT \\ \hline
%0 & 0.475 & 0.240 & 0.710 & \textbf{0.723} & 0.670 & 0.482 \\
1 & 0.537 & 0.420 & 0.709 & \textbf{0.724} & 0.665 & 0.489 \\
2 & 0.628 & 0.495 & \textbf{0.722} & 0.702 & 0.232 & 0.254 \\
3 & 0.627 & 0.595 & 0.701 & \textbf{0.704} & 0.234 & 0.212 \\
4 & 0.633 & 0.471 & \textbf{0.672} & 0.640 & 0.184 & 0.218 \\
5 & 0.638 & 0.524 & \textbf{0.654} & 0.637 & 0.129 & 0.192 \\
6 & \textbf{0.638} & 0.518 & 0.631 & 0.637 & 0.238 & 0.191 \\
7 & \textbf{0.615} & 0.478 & 0.537 & 0.539 & 0.201 & 0.196 \\
8 & \textbf{0.618} & 0.525 & 0.533 & 0.590 & 0.228 & 0.212 \\
9 & \textbf{0.639} & 0.459 & 0.533 & 0.562 & 0.190 & 0.192 \\
10 & \textbf{0.638} & 0.550 & 0.362 & 0.419 & 0.232 & 0.197 \\
11 & \textbf{0.636} & 0.561 & 0.443 & 0.225 & 0.204 & 0.195 \\
12 & \textbf{0.625} & 0.512 & 0.400 & 0.232 & 0.281 & 0.194 \\
13 & \textbf{0.628} & 0.554 & 0.343 & 0.232 & 0.239 & 0.191 \\
14 & \textbf{0.630} & 0.524 & 0.223 & 0.231 & 0.103 & 0.192 \\
15 & \textbf{0.641} & 0.551 & 0.414 & 0.231 & 0.192 & 0.193 \\
16 & \textbf{0.632} & 0.508 & 0.231 & 0.231 & 0.191 & 0.193 \\
17 & \textbf{0.635} & 0.492 & 0.201 & 0.231 & 0.230 & 0.209 \\
18 & \textbf{0.633} & 0.524 & 0.409 & 0.231 & 0.126 & 0.192 \\
19 & \textbf{0.636} & 0.564 & 0.204 & 0.231 & 0.074 & 0.214 \\
20 & \textbf{0.633} & 0.563 & 0.247 & 0.231 & 0.192 & 0.206 \\
21 & \textbf{0.619} & 0.498 & 0.217 & 0.231 & 0.024 & 0.190 \\
22 & \textbf{0.630} & 0.568 & 0.205 & 0.231 & 0.231 & 0.200 \\
23 & \textbf{0.637} & 0.475 & 0.193 & 0.231 & 0.024 & 0.208 \\
24 & \textbf{0.612} & 0.546 & 0.203 & 0.231 & 0.025 & 0.199 \\
25 & \textbf{0.636} & 0.483 & 0.231 & 0.231 & 0.024 & 0.204 \\
26 & \textbf{0.621} & 0.465 & 0.225 & 0.231 & 0.024 & 0.191 \\
27 & \textbf{0.649} & 0.517 & 0.245 & 0.231 & 0.024 & 0.192 \\
28 & \textbf{0.623} & 0.552 & 0.210 & 0.231 & 0.024 & 0.198 \\
29 & \textbf{0.638} & 0.502 & 0.201 & 0.190 & 0.024 & 0.213 \\
30 & \textbf{0.618} & 0.539 & 0.212 & 0.231 & 0.024 & 0.210 \\
\hline
\end{tabular}
\end{table}

\begin{table}[ht]
\centering
\caption{Node classification accuracy (\%) of HGAT-mean, HGAT-sum, GCN, GraphSAGE-mean, GraphSAGE-sum and GAT on the ogbn-arxiv dataset across different numbers of layers ($K$). \textit{Note: Bold values indicate the best performance at each depth ($K$).}}
\label{ogbnarxivAccuracy}
\begin{tabular}{c|ccccc}
\hline
Layers & HGAT-mean & HGAT-sum & GCN & GraphSAGE-mean & GraphSAGE-sum \\ \hline
%0 & 0.030 & 0.012 & \textbf{0.382} & 0.345 & 0.336 \\
1 & 0.162 & 0.031 & \textbf{0.382} & 0.345 & 0.340 \\
2 & 0.279 & 0.028 & \textbf{0.351} & 0.320 & 0.281 \\
3 & 0.272 & 0.000 & \textbf{0.326} & 0.288 & 0.182 \\
4 & 0.292 & 0.017 & \textbf{0.306} & 0.237 & 0.126 \\
5 & \textbf{0.290} & 0.087 & 0.249 & 0.207 & 0.037 \\
6 & \textbf{0.283} & 0.077 & 0.217 & 0.116 & 0.065 \\
7 & \textbf{0.279} & 0.174 & 0.140 & 0.097 & 0.030 \\
8 & \textbf{0.275} & 0.029 & 0.159 & 0.091 & 0.048 \\
9 & \textbf{0.276} & 0.017 & 0.111 & 0.083 & 0.039 \\
10 & \textbf{0.297} & 0.000 & 0.098 & 0.079 & 0.025 \\
11 & \textbf{0.271} & 0.021 & 0.070 & 0.065 & 0.059 \\
12 & \textbf{0.278} & 0.001 & 0.111 & 0.100 & 0.034 \\
13 & \textbf{0.280} & 0.017 & 0.062 & 0.063 & 0.050 \\
14 & \textbf{0.272} & 0.010 & 0.053 & 0.040 & 0.078 \\
15 & \textbf{0.275} & 0.021 & 0.033 & 0.037 & 0.046 \\
16 & \textbf{0.255} & 0.021 & 0.056 & 0.095 & 0.044 \\
17 & \textbf{0.249} & 0.020 & 0.030 & 0.051 & 0.073 \\
18 & \textbf{0.271} & 0.015 & 0.042 & 0.078 & 0.039 \\
19 & \textbf{0.280} & 0.049 & 0.075 & 0.066 & 0.069 \\
20 & \textbf{0.273} & 0.012 & 0.035 & 0.067 & 0.060 \\
21 & \textbf{0.272} & 0.024 & 0.032 & 0.053 & 0.089 \\
22 & \textbf{0.275} & 0.028 & 0.030 & 0.040 & 0.081 \\
23 & \textbf{0.264} & 0.032 & 0.028 & 0.033 & 0.048 \\
24 & \textbf{0.278} & 0.067 & 0.029 & 0.069 & 0.035 \\
25 & \textbf{0.273} & 0.016 & 0.036 & 0.055 & 0.075 \\
26 & \textbf{0.272} & 0.016 & 0.033 & 0.048 & 0.047 \\
27 & \textbf{0.265} & 0.015 & 0.037 & 0.059 & 0.128 \\
28 & \textbf{0.286} & 0.023 & 0.060 & 0.060 & 0.032 \\
29 & \textbf{0.279} & 0.047 & 0.070 & 0.054 & 0.044 \\
30 & \textbf{0.276} & 0.034 & 0.054 & 0.036 & 0.064 \\
\hline
\end{tabular}
\end{table}

\begin{table}[ht]
\centering
\caption{Node classification accuracy (\%) of HGAT-mean, HGAT-sum, GCN, GraphSAGE-mean, GraphSAGE-sum and GAT on the Amazon-Computers dataset across different numbers of layers ($K$). \textit{Note: Bold values indicate the best performance at each depth ($K$).}}
\label{amazoncomputersAccuracy}
\begin{tabular}{c|cccccc}
\hline
Layers & HGAT-mean & HGAT-sum & GCN & GraphSAGE-mean & GraphSAGE-sum & GAT \\ \hline
%0 & 0.538 & 0.568 & \textbf{0.833} & 0.780 & 0.769 & 0.657 \\
1 & 0.785 & 0.668 & \textbf{0.833} & 0.779 & 0.777 & 0.596 \\
2 & \textbf{0.782} & 0.701 & 0.699 & 0.279 & 0.330 & 0.384 \\
3 & \textbf{0.781} & 0.694 & 0.769 & 0.434 & 0.374 & 0.292 \\
4 & \textbf{0.789} & 0.678 & 0.738 & 0.469 & 0.397 & 0.293 \\
5 & \textbf{0.790} & 0.698 & 0.774 & 0.613 & 0.371 & 0.361 \\
6 & \textbf{0.773} & 0.676 & 0.742 & 0.636 & 0.366 & 0.340 \\
7 & \textbf{0.761} & 0.611 & 0.744 & 0.647 & 0.352 & 0.156 \\
8 & \textbf{0.759} & 0.580 & 0.180 & 0.641 & 0.276 & 0.159 \\
9 & \textbf{0.761} & 0.582 & 0.355 & 0.637 & 0.366 & 0.163 \\
10 & \textbf{0.759} & 0.539 & 0.624 & 0.510 & 0.062 & 0.159 \\
11 & \textbf{0.758} & 0.537 & 0.299 & 0.691 & 0.370 & 0.159 \\
12 & \textbf{0.757} & 0.530 & 0.606 & 0.369 & 0.365 & 0.167 \\
13 & \textbf{0.754} & 0.493 & 0.627 & 0.369 & 0.024 & 0.160 \\
14 & \textbf{0.749} & 0.496 & 0.401 & 0.369 & 0.104 & 0.379 \\
15 & \textbf{0.758} & 0.501 & 0.419 & 0.369 & 0.156 & 0.169 \\
16 & \textbf{0.754} & 0.488 & 0.369 & 0.369 & 0.040 & 0.361 \\
17 & \textbf{0.752} & 0.492 & 0.425 & 0.369 & 0.365 & 0.165 \\
18 & \textbf{0.744} & 0.481 & 0.419 & 0.369 & 0.062 & 0.379 \\
19 & \textbf{0.749} & 0.484 & 0.439 & 0.369 & 0.071 & 0.370 \\
20 & \textbf{0.748} & 0.492 & 0.414 & 0.371 & 0.038 & 0.361 \\
21 & \textbf{0.743} & 0.472 & 0.385 & 0.369 & 0.034 & 0.150 \\
22 & \textbf{0.747} & 0.469 & 0.487 & 0.369 & 0.030 & 0.159 \\
23 & \textbf{0.744} & 0.469 & 0.421 & 0.369 & 0.030 & 0.379 \\
24 & \textbf{0.744} & 0.477 & 0.365 & 0.369 & 0.030 & 0.379 \\
25 & \textbf{0.746} & 0.470 & 0.446 & 0.369 & 0.030 & 0.159 \\
26 & \textbf{0.743} & 0.470 & 0.442 & 0.369 & 0.034 & 0.379 \\
27 & \textbf{0.741} & 0.473 & 0.417 & 0.369 & 0.030 & 0.159 \\
28 & \textbf{0.743} & 0.469 & 0.461 & 0.369 & 0.030 & 0.347 \\
29 & \textbf{0.740} & 0.466 & 0.436 & 0.369 & 0.030 & 0.166 \\
30 & \textbf{0.739} & 0.462 & 0.401 & 0.379 & 0.030 & 0.159 \\
\hline
\end{tabular}
\end{table}

\begin{table}[ht]
\centering
\caption{Node classification accuracy (\%) of HGAT-mean, HGAT-sum, GCN, GraphSAGE-mean, GraphSAGE-sum and GAT on the Amazon-Photo dataset across different numbers of layers ($K$). \textit{Note: Bold values indicate the best performance at each depth ($K$).}}
\label{amazonphotoAccuracy}
\begin{tabular}{c|cccccc}
\hline
Layers & HGAT-mean & HGAT-sum & GCN & GraphSAGE-mean & GraphSAGE-sum & GAT \\ \hline
%0 & 0.690 & 0.678 & \textbf{0.890} & 0.868 & 0.869 & 0.724 \\
1 & 0.862 & 0.739 & \textbf{0.900} & 0.862 & 0.857 & 0.779 \\
2 & \textbf{0.857} & 0.774 & 0.497 & 0.259 & 0.263 & 0.485 \\
3 & \textbf{0.857} & 0.792 & 0.847 & 0.645 & 0.110 & 0.431 \\
4 & \textbf{0.859} & 0.771 & 0.825 & 0.813 & 0.217 & 0.266 \\
5 & \textbf{0.858} & 0.764 & 0.809 & 0.683 & 0.125 & 0.223 \\
6 & \textbf{0.855} & 0.765 & 0.846 & 0.782 & 0.117 & 0.180 \\
7 & \textbf{0.838} & 0.765 & 0.821 & 0.809 & 0.223 & 0.165 \\
8 & \textbf{0.827} & 0.759 & 0.776 & 0.757 & 0.396 & 0.126 \\
9 & \textbf{0.836} & 0.729 & 0.738 & 0.817 & 0.256 & 0.160 \\
10 & \textbf{0.828} & 0.725 & 0.389 & 0.800 & 0.256 & 0.134 \\
11 & \textbf{0.819} & 0.714 & 0.760 & 0.776 & 0.134 & 0.138 \\
12 & \textbf{0.825} & 0.704 & 0.543 & 0.257 & 0.258 & 0.147 \\
13 & \textbf{0.815} & 0.691 & 0.608 & 0.259 & 0.255 & 0.176 \\
14 & \textbf{0.820} & 0.690 & 0.395 & 0.259 & 0.296 & 0.161 \\
15 & \textbf{0.822} & 0.683 & 0.550 & 0.256 & 0.107 & 0.130 \\
16 & \textbf{0.806} & 0.687 & 0.429 & 0.257 & 0.124 & 0.169 \\
17 & \textbf{0.809} & 0.675 & 0.325 & 0.257 & 0.289 & 0.169 \\
18 & \textbf{0.809} & 0.679 & 0.446 & 0.257 & 0.092 & 0.160 \\
19 & \textbf{0.809} & 0.668 & 0.613 & 0.257 & 0.260 & 0.122 \\
20 & \textbf{0.808} & 0.677 & 0.432 & 0.259 & 0.256 & 0.133 \\
21 & \textbf{0.803} & 0.665 & 0.420 & 0.257 & 0.050 & 0.133 \\
22 & \textbf{0.816} & 0.662 & 0.489 & 0.257 & 0.218 & 0.133 \\
23 & \textbf{0.799} & 0.660 & 0.345 & 0.257 & 0.046 & 0.120 \\
24 & \textbf{0.806} & 0.659 & 0.453 & 0.257 & 0.046 & 0.130 \\
25 & \textbf{0.801} & 0.661 & 0.410 & 0.257 & 0.046 & 0.120 \\
26 & \textbf{0.801} & 0.647 & 0.430 & 0.257 & 0.046 & 0.126 \\
27 & \textbf{0.801} & 0.655 & 0.506 & 0.257 & 0.046 & 0.169 \\
28 & \textbf{0.802} & 0.655 & 0.508 & 0.257 & 0.046 & 0.137 \\
29 & \textbf{0.804} & 0.648 & 0.507 & 0.257 & 0.046 & 0.169 \\
30 & \textbf{0.789} & 0.650 & 0.448 & 0.257 & 0.046 & 0.131 \\
\hline
\end{tabular}
\end{table}

%%%%%%%%%%%%%%%%%%%%%

% Acknowledgements and Disclosure of Funding should go at the end, before appendices and references

%\acks{All acknowledgements go at the end of the paper before appendices and references.
%Moreover, you are required to declare funding (financial activities supporting the
%submitted work) and competing interests (related financial activities outside the submitted work).
%More information about this disclosure can be found on the JMLR website.}


\clearpage
\vskip 0.2in
\bibliography{sample}

\end{document}

%% file: figureTex/linearGraph.tex
\begin{tikzpicture}[
    node distance=.8cm, % Adjust spacing between nodes
    %every node/.style={circle, draw, minimum size=8mm} % Node style (circles with text)
  ]
  
  % Define nodes in order (left to right)
  \node (g) {g};
  \node[right of=g] (e) {e};
  \node[right of=e] (c) {c};
  \node[right of=c] (a) {a};
  \node[right of=a] (b) {b};
  \node[right of=b] (d) {d};
  \node[right of=d] (f) {f};

  % Connect nodes with solid edges
  \draw[thick] (g) -- (e) -- (c) -- (a) -- (b) -- (d) -- (f);
\end{tikzpicture}

%% file: figureTex/linearGraphComputationTwoLevelDeterministic.tex
\begin{tikzpicture}[
    level 1/.style = {sibling distance = 2.1cm, level distance = .8cm},
    level 2/.style = {sibling distance = .7cm, level distance = 1cm},
    edge from parent/.style={draw, latex-}
]
	% Root node
	\node {$\mathbf{h}_a^2$}
	% First child
	child {node {$\mathbf{h}_a^1$}
                    child {node {$\mathbf{h}_a^0$}}
                    child {node {$\mathbf{h}_b^0$}}
                    child {node {$\mathbf{h}_c^0$}}}
	% Second child
	child  {node {$\mathbf{h}_b^1$}
                    child {node {$ \mathbf{h}_b^0$}}
                    child {node {$\mathbf{h }_a^0$}}
                    child {node {$\mathbf{h}_d^0$}}}
	% Third child
	child {node {$\mathbf{h}_c^1$}
                    child {node {$ \mathbf{h}_c^0$}}
                    child {node {$\mathbf{h }_a^0$}}
                    child {node {$\mathbf{h}_e^0$}}};
\end{tikzpicture}

%% file: figureTex/linearGraphWithAddedNode.tex
\begin{tikzpicture}[
    node distance=.4cm, % Horizontal spacing between nodes
    %every node/.style={circle, draw, minimum size=8mm} % Consistent node style
  ]
  
  % Main nodes (left to right)
  \node (g) {g};
  \node[right= of g] (e) {e};
  \node[right= of e] (c) {c};
  \node[right= of c] (a) {a};
  \node[right= of a] (b) {b};
  \node[right= of b] (d) {d};
  \node[right= of d] (f) {f};

  % Calculate midpoint between a and b
  \coordinate (mid-ab) at ($(a)!0.5!(b)$);
  
  % Add node h 1.5cm below the midpoint
  \node[below=.4cm of mid-ab] (h) {h};

  % Edges (original chain + connections to h)
  \draw[thick] (g) -- (e) -- (c) -- (a) -- (b) -- (d) -- (f);
  \draw[thick] (h) -- (a);
  \draw[thick] (h) -- (b);
\end{tikzpicture}

%% file: figureTex/linearGraphAddedNodeComputationTwoLevelDeterministic.tex
\begin{tikzpicture}[
    level 1/.style = {sibling distance = 2.7cm, level distance = .8cm},
    level 2/.style = {sibling distance = .7cm, level distance = 1cm},
    edge from parent/.style={draw, latex-}
]
	% Root node
	\node {$\mathbf{h}_a^2$}
	% First child
	child {node {$\mathbf{h}_a^1$}
                    child {node {$\mathbf{h}_a^0$}}
                    child {node {$\mathbf{h}_b^0$}}
                    child {node {$\mathbf{h}_c^0$}}
                    child {node {$\mathbf{h}_h^0$}}}
	% Second child
	child  {node {$\mathbf{h}_b^1$}
                    child {node {$ \mathbf{h}_b^0$}}
                    child {node {$\mathbf{h }_a^0$}}
                    child {node {$\mathbf{h}_d^0$}}
                    child {node {$\mathbf{h}_h^0$}}}
	% Third child
	child {node {$\mathbf{h}_c^1$}
                    child {node {$ \mathbf{h}_c^0$}}
                    child {node {$\mathbf{h }_a^0$}}
                    child {node {$\mathbf{h}_e^0$}}}
    child {node {$\mathbf{h}_h^1$}
                    child {node {$ \mathbf{h}_h^0$}}
                    child {node {$\mathbf{h }_a^0$}}
                    child {node {$\mathbf{h}_b^0$}}};
\end{tikzpicture}

%% file: figureTex/linearGraphComputationThreeLevelDeterministic.tex
\begin{tikzpicture}[
    level 1/.style = {sibling distance = 5.3cm, level distance = .4cm},
    level 2/.style = {sibling distance = 2cm, level distance = .75cm},
    level 3/.style = {sibling distance = .7cm, level distance = .75cm},
    edge label/.style = {font=\tiny},
    edge from parent/.style={draw, latex-}
]
	% Root node
	\node {$\mathbf{h}_a^3$}
	% First child
	child {node {$\mathbf{h}_a^2$}
                    child {node {$\mathbf{h}_a^1$}
                            child {node {$\mathbf{h}_a^0$}}
                            child {node {$\mathbf{h}_b^0$}}
                            child {node {$\mathbf{h}_c^0$}}}
                    child {node {$\mathbf{h}_b^1$}
                            child {node {$\mathbf{h}_b^0$}}
                            child {node {$\mathbf{h}_a^0$}}
                            child {node {$\mathbf{h}_d^0$}}}
                    child {node {$\mathbf{h}_c^1$}
                            child {node {$\mathbf{h}_c^0$}}
                            child {node {$\mathbf{h}_a^0$}}
                            child {node {$\mathbf{h}_e^0$}}}}
	% Second child
	child[yshift=-.7cm] {node {$\mathbf{h}_b^2$}
                    child {node {$ \mathbf{h}_b^1$}
                            child {node {$\mathbf{h}_b^0$}}
                            child {node {$\mathbf{h}_a^0$}}
                            child {node {$\mathbf{h}_d^0$}}}
                    child {node {$\mathbf{h }_a^1$}
                            child {node {$\mathbf{h}_a^0$}}
                            child {node {$\mathbf{h}_b^0$}}
                            child {node {$\mathbf{h}_c^0$}}}
                    child {node {$\mathbf{h}_d^1$}
                            child {node {$\mathbf{h}_d^0$}}
                            child {node {$\mathbf{h}_b^0$}}
                            child {node {$\mathbf{h}_f^0$}}}}
	% Third child
	child {node {$\mathbf{h}_c^2$}
                    child {node {$ \mathbf{h}_c^1$}
                            child {node {$\mathbf{h}_c^0$}}
                            child {node {$\mathbf{h}_a^0$}}
                            child {node {$\mathbf{h}_e^0$}}}
                    child {node {$\mathbf{h }_a^1$}
                            child {node {$\mathbf{h}_a^0$}}
                            child {node {$\mathbf{h}_b^0$}}
                            child {node {$\mathbf{h}_c^0$}}}
                    child {node {$\mathbf{h}_e^1$}
                            child {node {$\mathbf{h}_e^0$}}
                            child {node {$\mathbf{h}_c^0$}}
                            child {node {$\mathbf{h}_g^0$}}}};
\end{tikzpicture}

%% file: figureTex/linearGraphComputationTwoLevelRandom.tex
\begin{tikzpicture}[
    level 1/.style = {sibling distance = 2.1cm, level distance = 1.1cm},
    level 2/.style = {sibling distance = .8cm, level distance = 1.1cm},
    edge label/.style = {font=\tiny},
    edge from parent/.style={draw, latex-}
]
	% Root node
	\node {$\mathbf{h}_a^2$}
	% First child
	child {node {$\mathbf{h}_a^1$} 
                    child {node {$\mathbf{h}_a^0$} edge from parent node[edge label, left] {\color{red}$1$}}
                    child {node {$\mathbf{h}_b^0$} edge from parent node[edge label, left] {\color{red}$\frac{1}{2}$}}
                    child {node {$\mathbf{h}_c^0$} edge from parent node[edge label, left] {\color{red}$\frac{1}{2}$}}
                    edge from parent node[edge label, above left] {\color{red}$1$}}
	% Second child
	child  {node {$\mathbf{h}_b^1$}
                    child {node {$ \mathbf{h}_b^0$} edge from parent node[edge label, left] {\color{red}$1$}}
                    child {node {$\mathbf{h }_a^0$} edge from parent node[edge label, left] {\color{red}$\frac{1}{2}$}}
                    child {node {$\mathbf{h}_d^0$} edge from parent node[edge label, left] {\color{red}$\frac{1}{2}$}}
                    edge from parent node[edge label, above left] {\color{red}$\frac{1}{2}$}}
	% Third child
	child {node {$\mathbf{h}_c^1$}
                    child {node {$ \mathbf{h}_c^0$} edge from parent node[edge label, left] {\color{red}$1$}}
                    child {node {$\mathbf{h }_a^0$} edge from parent node[edge label, left] {\color{red}$\frac{1}{2}$}}
                    child {node {$\mathbf{h}_e^0$} edge from parent node[edge label, left] {\color{red}$\frac{1}{2}$}}
                    edge from parent node[edge label, above right] {\color{red}$\frac{1}{2}$}};
\end{tikzpicture}

%% file: figureTex/linearGraphAddedNodeComputationTwoLevelRandom.tex
\begin{tikzpicture}[
    level 1/.style = {sibling distance = 4.5cm, level distance = 1.5cm},
    level 2/.style = {sibling distance = 1cm, level distance = 1.2cm},
    edge label/.style = {font=\tiny},
    edge from parent/.style={draw, latex-}
]
	% Root node
	\node {$\mathbf{h}_a^2$}
	% First child
	child {node {$\mathbf{h}_a^1$}
                    child {node {$\mathbf{h}_a^0$} edge from parent node[edge label, left] {\color{red}$1$}}
                    child {node {$\mathbf{h}_b^0$} edge from parent node[edge label, left] {\color{red}$\frac{1}{3}$}}
                    child {node {$\mathbf{h}_c^0$} edge from parent node[edge label, left] {\color{red}$\frac{1}{3}$}}
                    child {node {$\mathbf{h}_h^0$} edge from parent node[edge label, left] {\color{red}$\frac{1}{3}$}}
                    edge from parent node[edge label, above left] {\color{red}$1$}}
	% Second child
	child  {node {$\mathbf{h}_b^1$}
                    child {node {$ \mathbf{h}_b^0$} edge from parent node[edge label, left] {\color{red}$1$}}
                    child {node {$\mathbf{h }_a^0$} edge from parent node[edge label, left] {\color{red}$\frac{1}{3}$}}
                    child {node {$\mathbf{h}_d^0$} edge from parent node[edge label, left] {\color{red}$\frac{1}{3}$}}
                    child {node {$\mathbf{h}_h^0$} edge from parent node[edge label, left] {\color{red}$\frac{1}{3}$}}
                    edge from parent node[edge label, above left] {\color{red}$\frac{1}{3}$}}
	% Third child
	child {node {$\mathbf{h}_c^1$}
                    child {node {$ \mathbf{h}_c^0$} edge from parent node[edge label, left] {\color{red}$1$}}
                    child {node {$\mathbf{h }_a^0$} edge from parent node[edge label, left] {\color{red}$\frac{1}{2}$}}
                    child {node {$\mathbf{h}_e^0$} edge from parent node[edge label, left] {\color{red}$\frac{1}{2}$}}
                    edge from parent node[edge label, above right] {\color{red}$\frac{1}{3}$}}
    child {node {$\mathbf{h}_h^1$}
                    child {node {$ \mathbf{h}_h^0$} edge from parent node[edge label, left] {\color{red}$1$}}
                    child {node {$\mathbf{h }_a^0$} edge from parent node[edge label, left] {\color{red}$\frac{1}{2}$}}
                    child {node {$\mathbf{h}_b^0$} edge from parent node[edge label, left] {\color{red}$\frac{1}{2}$}}
                    edge from parent node[edge label, above right] {\color{red}$\frac{1}{3}$}};
\end{tikzpicture}

%% file: figureTex/linearGraphComputationThreeLevelRandom.tex
\begin{tikzpicture}[
    level 1/.style = {sibling distance = 5.1cm, level distance = .8cm},
    level 2/.style = {sibling distance = 2.05cm},
    level 3/.style = {sibling distance = .8cm},
    edge label/.style = {font=\tiny},
    edge from parent/.style={draw, latex-}
]
	% Root node
	\node {$\mathbf{h}_a^3$}
	% First child
	child {node {$\mathbf{h}_a^2$}
                    child {node {$\mathbf{h}_a^1$}
                            child {node {$\mathbf{h}_a^0$} edge from parent node[edge label, left] {\color{red}$1$}}
                            child {node {$\mathbf{h}_b^0$} edge from parent node[edge label, left] {\color{red}$\frac{1}{2}$}}
                            child {node {$\mathbf{h}_c^0$} edge from parent node[edge label, left] {\color{red}$\frac{1}{2}$}}
                            edge from parent node[edge label, left] {\color{red}$1$}}
                    child {node {$\mathbf{h}_b^1$}
                            child {node {$\mathbf{h}_b^0$} edge from parent node[edge label, left] {\color{red}$1$}}
                            child {node {$\mathbf{h}_a^0$} edge from parent node[edge label, left] {\color{red}$\frac{1}{2}$}}
                            child {node {$\mathbf{h}_d^0$} edge from parent node[edge label, left] {\color{red}$\frac{1}{2}$}}
                            edge from parent node[edge label, left] {\color{red}$\frac{1}{2}$}}
                    child {node {$\mathbf{h}_c^1$}
                            child {node {$\mathbf{h}_c^0$} edge from parent node[edge label, left] {\color{red}$1$}}
                            child {node {$\mathbf{h}_a^0$} edge from parent node[edge label, left] {\color{red}$\frac{1}{2}$}}
                            child {node {$\mathbf{h}_e^0$} edge from parent node[edge label, left] {\color{red}$\frac{1}{2}$}}
                            edge from parent node[edge label, left] {\color{red}$\frac{1}{2}$}}
                    edge from parent node[edge label, above left] {\color{red}$1$}}
	% Second child
	child[yshift=-1.25cm]  {node {$\mathbf{h}_b^2$}
                    child {node {$ \mathbf{h}_b^1$}
                            child {node {$\mathbf{h}_b^0$} edge from parent node[edge label, left] {\color{red}$1$}}
                            child {node {$\mathbf{h}_a^0$} edge from parent node[edge label, left] {\color{red}$\frac{1}{2}$}}
                            child {node {$\mathbf{h}_d^0$} edge from parent node[edge label, left] {\color{red}$\frac{1}{2}$}}
                            edge from parent node[edge label, left] {\color{red}$1$}}
                    child {node {$\mathbf{h }_a^1$}
                            child {node {$\mathbf{h}_a^0$} edge from parent node[edge label, left] {\color{red}$1$}}
                            child {node {$\mathbf{h}_b^0$} edge from parent node[edge label, left] {\color{red}$\frac{1}{2}$}}
                            child {node {$\mathbf{h}_c^0$} edge from parent node[edge label, left] {\color{red}$\frac{1}{2}$}}
                            edge from parent node[edge label, left] {\color{red}$\frac{1}{2}$}}
                    child {node {$\mathbf{h}_d^1$}
                            child {node {$\mathbf{h}_d^0$} edge from parent node[edge label, left] {\color{red}$1$}}
                            child {node {$\mathbf{h}_b^0$} edge from parent node[edge label, left] {\color{red}$\frac{1}{2}$}}
                            child {node {$\mathbf{h}_f^0$} edge from parent node[edge label, left] {\color{red}$\frac{1}{2}$}}
                            edge from parent node[edge label, left] {\color{red}$\frac{1}{2}$}}
                    edge from parent node[edge label, left] {\color{red}$\frac{1}{2}$}}
	% Third child
	child {node {$\mathbf{h}_c^2$}
                    child {node {$ \mathbf{h}_c^1$}
                            child {node {$\mathbf{h}_c^0$} edge from parent node[edge label, left] {\color{red}$1$}}
                            child {node {$\mathbf{h}_a^0$} edge from parent node[edge label, left] {\color{red}$\frac{1}{2}$}}
                            child {node {$\mathbf{h}_e^0$} edge from parent node[edge label, left] {\color{red}$\frac{1}{2}$}}
                            edge from parent node[edge label, left] {\color{red}$1$}}
                    child {node {$\mathbf{h }_a^1$}
                            child {node {$\mathbf{h}_a^0$} edge from parent node[edge label, left] {\color{red}$1$}}
                            child {node {$\mathbf{h}_b^0$} edge from parent node[edge label, left] {\color{red}$\frac{1}{2}$}}
                            child {node {$\mathbf{h}_c^0$} edge from parent node[edge label, left] {\color{red}$\frac{1}{2}$}}
                            edge from parent node[edge label, left] {\color{red}$\frac{1}{2}$}}
                    child {node {$\mathbf{h}_e^1$}
                            child {node {$\mathbf{h}_e^0$} edge from parent node[edge label, left] {\color{red}$1$}}
                            child {node {$\mathbf{h}_c^0$} edge from parent node[edge label, left] {\color{red}$\frac{1}{2}$}}
                            child {node {$\mathbf{h}_g^0$} edge from parent node[edge label, left] {\color{red}$\frac{1}{2}$}}
                            edge from parent node[edge label, left] {\color{red}$\frac{1}{2}$}}
                    edge from parent node[edge label, above right] {\color{red}$\frac{1}{2}$}};
\end{tikzpicture}

%% file: figureTex/proofFigure.tex
\begin{tikzpicture}[level distance=10mm, sibling distance=15mm,
  edge from parent path=
{(\tikzparentnode.south) -- (\tikzchildnode.north)}]
  \node {$\mathbf{h}_v^K$}
    child { node[shape=isosceles triangle, inner sep=-11pt, minimum width=.1in, draw, shape border rotate=90, inner ysep=2pt, anchor=apex, align=center, label=above:$\mathbf{n}_v^0$] {\footnotesize \footnotesize Each\\
    \footnotesize of node\\
    \footnotesize $u$'s $0$ hop\\
    \footnotesize neighbors\\
    \footnotesize contribute\\
    \footnotesize exactly once}}
    child { node {$\dots$} edge from parent[draw=none]}
    child { node[shape=isosceles triangle, inner sep=-11pt, minimum width=.1in, draw, shape border rotate=90, inner ysep=2pt, anchor=apex, align=center, label={[label distance=.2cm]87:$\mathbf{n}_v^k$}] {\footnotesize \footnotesize Each\\
    \footnotesize of node\\
    \footnotesize $u$'s $k$ hop\\
    \footnotesize neighbors\\
    \footnotesize contribute\\
    \footnotesize exactly once}}
    child { node {$\dots$} edge from parent[draw=none]}
    child { node[shape=isosceles triangle, inner sep=-11pt, minimum width=.1in, draw, shape border rotate=90, inner ysep=2pt, anchor=apex, align=center, label=above:$\mathbf{n}_v^K$] {\footnotesize \footnotesize Each\\
    \footnotesize of node\\
    \footnotesize $u$'s $K$ hop\\
    \footnotesize neighbors\\
    \footnotesize contribute\\
    \footnotesize exactly once}}
  ;
  
  %\color{Orchid}
  %\node[align=center] (root) at (2.5, 0) {Attention weights\\(Ignored in the Theorem)};
  %\node (lambda0) at (-1.7, -1.3) {$\lambda_0$};
  %\node (lambdak) at (0.2, -1.3) {$\lambda_k$};
  %\node (lambdaK) at (1.7, -1.3) {$\lambda_k$};
  %\draw[->] (root) -> (lambda0);
  %\draw[->] (root) -> (lambdak);
  %\draw[->] (root) -> (lambdaK);
\end{tikzpicture}

%% file: Images/combined_legend.pgf
%% Creator: Matplotlib, PGF backend
%%
%% To include the figure in your LaTeX document, write
%%   \input{<filename>.pgf}
%%
%% Make sure the required packages are loaded in your preamble
%%   \usepackage{pgf}
%%
%% Also ensure that all the required font packages are loaded; for instance,
%% the lmodern package is sometimes necessary when using math font.
%%   \usepackage{lmodern}
%%
%% Figures using additional raster images can only be included by \input if
%% they are in the same directory as the main LaTeX file. For loading figures
%% from other directories you can use the `import` package
%% and then include the figures with
%%   \import{<path to file>}{<filename>.pgf}
%%
%% Matplotlib used the following preamble
%%
\begingroup%
\makeatletter%
\begin{pgfpicture}%
\pgfpathrectangle{\pgfpointorigin}{\pgfqpoint{8.165779in}{0.275339in}}%
\pgfusepath{use as bounding box, clip}%
\begin{pgfscope}%
\pgfsetbuttcap%
\pgfsetmiterjoin%
\definecolor{currentfill}{rgb}{1.000000,1.000000,1.000000}%
\pgfsetfillcolor{currentfill}%
\pgfsetlinewidth{0.000000pt}%
\definecolor{currentstroke}{rgb}{1.000000,1.000000,1.000000}%
\pgfsetstrokecolor{currentstroke}%
\pgfsetdash{}{0pt}%
\pgfpathmoveto{\pgfqpoint{0.000000in}{0.000000in}}%
\pgfpathlineto{\pgfqpoint{8.165779in}{0.000000in}}%
\pgfpathlineto{\pgfqpoint{8.165779in}{0.275339in}}%
\pgfpathlineto{\pgfqpoint{0.000000in}{0.275339in}}%
\pgfpathlineto{\pgfqpoint{0.000000in}{0.000000in}}%
\pgfpathclose%
\pgfusepath{fill}%
\end{pgfscope}%
\begin{pgfscope}%
\pgfsetbuttcap%
\pgfsetmiterjoin%
\definecolor{currentfill}{rgb}{1.000000,1.000000,1.000000}%
\pgfsetfillcolor{currentfill}%
\pgfsetlinewidth{0.629696pt}%
\definecolor{currentstroke}{rgb}{0.000000,0.000000,0.000000}%
\pgfsetstrokecolor{currentstroke}%
\pgfsetdash{}{0pt}%
\pgfpathmoveto{\pgfqpoint{0.020000in}{0.020000in}}%
\pgfpathlineto{\pgfqpoint{8.145779in}{0.020000in}}%
\pgfpathlineto{\pgfqpoint{8.145779in}{0.255339in}}%
\pgfpathlineto{\pgfqpoint{0.020000in}{0.255339in}}%
\pgfpathlineto{\pgfqpoint{0.020000in}{0.020000in}}%
\pgfpathclose%
\pgfusepath{stroke,fill}%
\end{pgfscope}%
\begin{pgfscope}%
\pgfsetrectcap%
\pgfsetroundjoin%
\pgfsetlinewidth{1.259393pt}%
\definecolor{currentstroke}{rgb}{1.000000,0.160784,0.149020}%
\pgfsetstrokecolor{currentstroke}%
\pgfsetdash{}{0pt}%
\pgfpathmoveto{\pgfqpoint{0.075556in}{0.151173in}}%
\pgfpathlineto{\pgfqpoint{0.214444in}{0.151173in}}%
\pgfpathlineto{\pgfqpoint{0.353333in}{0.151173in}}%
\pgfusepath{stroke}%
\end{pgfscope}%
\begin{pgfscope}%
\definecolor{textcolor}{rgb}{0.000000,0.000000,0.000000}%
\pgfsetstrokecolor{textcolor}%
\pgfsetfillcolor{textcolor}%
\pgftext[x=0.464444in,y=0.102562in,left,base]{\color{textcolor}\rmfamily\fontsize{10.000000}{12.000000}\selectfont HGAT-mean}%
\end{pgfscope}%
\begin{pgfscope}%
\pgfsetrectcap%
\pgfsetroundjoin%
\pgfsetlinewidth{1.259393pt}%
\definecolor{currentstroke}{rgb}{0.945098,0.447059,0.827451}%
\pgfsetstrokecolor{currentstroke}%
\pgfsetdash{}{0pt}%
\pgfpathmoveto{\pgfqpoint{1.518651in}{0.151173in}}%
\pgfpathlineto{\pgfqpoint{1.657540in}{0.151173in}}%
\pgfpathlineto{\pgfqpoint{1.796429in}{0.151173in}}%
\pgfusepath{stroke}%
\end{pgfscope}%
\begin{pgfscope}%
\definecolor{textcolor}{rgb}{0.000000,0.000000,0.000000}%
\pgfsetstrokecolor{textcolor}%
\pgfsetfillcolor{textcolor}%
\pgftext[x=1.907540in,y=0.102562in,left,base]{\color{textcolor}\rmfamily\fontsize{10.000000}{12.000000}\selectfont HGAT-sum}%
\end{pgfscope}%
\begin{pgfscope}%
\pgfsetrectcap%
\pgfsetroundjoin%
\pgfsetlinewidth{1.259393pt}%
\definecolor{currentstroke}{rgb}{0.305882,0.792157,0.549020}%
\pgfsetstrokecolor{currentstroke}%
\pgfsetdash{}{0pt}%
\pgfpathmoveto{\pgfqpoint{2.885357in}{0.151173in}}%
\pgfpathlineto{\pgfqpoint{3.024246in}{0.151173in}}%
\pgfpathlineto{\pgfqpoint{3.163135in}{0.151173in}}%
\pgfusepath{stroke}%
\end{pgfscope}%
\begin{pgfscope}%
\definecolor{textcolor}{rgb}{0.000000,0.000000,0.000000}%
\pgfsetstrokecolor{textcolor}%
\pgfsetfillcolor{textcolor}%
\pgftext[x=3.274246in,y=0.102562in,left,base]{\color{textcolor}\rmfamily\fontsize{10.000000}{12.000000}\selectfont GCN}%
\end{pgfscope}%
\begin{pgfscope}%
\pgfsetrectcap%
\pgfsetroundjoin%
\pgfsetlinewidth{1.259393pt}%
\definecolor{currentstroke}{rgb}{0.000000,0.549020,1.000000}%
\pgfsetstrokecolor{currentstroke}%
\pgfsetdash{}{0pt}%
\pgfpathmoveto{\pgfqpoint{3.865489in}{0.151173in}}%
\pgfpathlineto{\pgfqpoint{4.004378in}{0.151173in}}%
\pgfpathlineto{\pgfqpoint{4.143266in}{0.151173in}}%
\pgfusepath{stroke}%
\end{pgfscope}%
\begin{pgfscope}%
\definecolor{textcolor}{rgb}{0.000000,0.000000,0.000000}%
\pgfsetstrokecolor{textcolor}%
\pgfsetfillcolor{textcolor}%
\pgftext[x=4.254378in,y=0.102562in,left,base]{\color{textcolor}\rmfamily\fontsize{10.000000}{12.000000}\selectfont GraphSAGE-mean}%
\end{pgfscope}%
\begin{pgfscope}%
\pgfsetrectcap%
\pgfsetroundjoin%
\pgfsetlinewidth{1.259393pt}%
\definecolor{currentstroke}{rgb}{0.000000,0.223529,0.490196}%
\pgfsetstrokecolor{currentstroke}%
\pgfsetdash{}{0pt}%
\pgfpathmoveto{\pgfqpoint{5.670661in}{0.151173in}}%
\pgfpathlineto{\pgfqpoint{5.809549in}{0.151173in}}%
\pgfpathlineto{\pgfqpoint{5.948438in}{0.151173in}}%
\pgfusepath{stroke}%
\end{pgfscope}%
\begin{pgfscope}%
\definecolor{textcolor}{rgb}{0.000000,0.000000,0.000000}%
\pgfsetstrokecolor{textcolor}%
\pgfsetfillcolor{textcolor}%
\pgftext[x=6.059549in,y=0.102562in,left,base]{\color{textcolor}\rmfamily\fontsize{10.000000}{12.000000}\selectfont GraphSAGE-sum}%
\end{pgfscope}%
\begin{pgfscope}%
\pgfsetrectcap%
\pgfsetroundjoin%
\pgfsetlinewidth{1.259393pt}%
\definecolor{currentstroke}{rgb}{0.000000,0.525490,0.192157}%
\pgfsetstrokecolor{currentstroke}%
\pgfsetdash{}{0pt}%
\pgfpathmoveto{\pgfqpoint{7.399443in}{0.151173in}}%
\pgfpathlineto{\pgfqpoint{7.538332in}{0.151173in}}%
\pgfpathlineto{\pgfqpoint{7.677221in}{0.151173in}}%
\pgfusepath{stroke}%
\end{pgfscope}%
\begin{pgfscope}%
\definecolor{textcolor}{rgb}{0.000000,0.000000,0.000000}%
\pgfsetstrokecolor{textcolor}%
\pgfsetfillcolor{textcolor}%
\pgftext[x=7.788332in,y=0.102562in,left,base]{\color{textcolor}\rmfamily\fontsize{10.000000}{12.000000}\selectfont GAT}%
\end{pgfscope}%
\end{pgfpicture}%
\makeatother%
\endgroup%

%% file: Images/Ablation/HGAT_SUM/combined_legend.pgf
%% Creator: Matplotlib, PGF backend
%%
%% To include the figure in your LaTeX document, write
%%   \input{<filename>.pgf}
%%
%% Make sure the required packages are loaded in your preamble
%%   \usepackage{pgf}
%%
%% Also ensure that all the required font packages are loaded; for instance,
%% the lmodern package is sometimes necessary when using math font.
%%   \usepackage{lmodern}
%%
%% Figures using additional raster images can only be included by \input if
%% they are in the same directory as the main LaTeX file. For loading figures
%% from other directories you can use the `import` package
%% and then include the figures with
%%   \import{<path to file>}{<filename>.pgf}
%%
%% Matplotlib used the following preamble
%%
\begingroup%
\makeatletter%
\begin{pgfpicture}%
\pgfpathrectangle{\pgfpointorigin}{\pgfqpoint{3.732133in}{0.275339in}}%
\pgfusepath{use as bounding box, clip}%
\begin{pgfscope}%
\pgfsetbuttcap%
\pgfsetmiterjoin%
\definecolor{currentfill}{rgb}{1.000000,1.000000,1.000000}%
\pgfsetfillcolor{currentfill}%
\pgfsetlinewidth{0.000000pt}%
\definecolor{currentstroke}{rgb}{1.000000,1.000000,1.000000}%
\pgfsetstrokecolor{currentstroke}%
\pgfsetdash{}{0pt}%
\pgfpathmoveto{\pgfqpoint{0.000000in}{0.000000in}}%
\pgfpathlineto{\pgfqpoint{3.732133in}{0.000000in}}%
\pgfpathlineto{\pgfqpoint{3.732133in}{0.275339in}}%
\pgfpathlineto{\pgfqpoint{0.000000in}{0.275339in}}%
\pgfpathlineto{\pgfqpoint{0.000000in}{0.000000in}}%
\pgfpathclose%
\pgfusepath{fill}%
\end{pgfscope}%
\begin{pgfscope}%
\pgfsetbuttcap%
\pgfsetmiterjoin%
\definecolor{currentfill}{rgb}{1.000000,1.000000,1.000000}%
\pgfsetfillcolor{currentfill}%
\pgfsetlinewidth{0.629696pt}%
\definecolor{currentstroke}{rgb}{0.000000,0.000000,0.000000}%
\pgfsetstrokecolor{currentstroke}%
\pgfsetdash{}{0pt}%
\pgfpathmoveto{\pgfqpoint{0.020000in}{0.020000in}}%
\pgfpathlineto{\pgfqpoint{3.712133in}{0.020000in}}%
\pgfpathlineto{\pgfqpoint{3.712133in}{0.255339in}}%
\pgfpathlineto{\pgfqpoint{0.020000in}{0.255339in}}%
\pgfpathlineto{\pgfqpoint{0.020000in}{0.020000in}}%
\pgfpathclose%
\pgfusepath{stroke,fill}%
\end{pgfscope}%
\begin{pgfscope}%
\pgfsetrectcap%
\pgfsetroundjoin%
\pgfsetlinewidth{1.259393pt}%
\definecolor{currentstroke}{rgb}{1.000000,0.160784,0.149020}%
\pgfsetstrokecolor{currentstroke}%
\pgfsetdash{}{0pt}%
\pgfpathmoveto{\pgfqpoint{0.075556in}{0.151173in}}%
\pgfpathlineto{\pgfqpoint{0.214444in}{0.151173in}}%
\pgfpathlineto{\pgfqpoint{0.353333in}{0.151173in}}%
\pgfusepath{stroke}%
\end{pgfscope}%
\begin{pgfscope}%
\definecolor{textcolor}{rgb}{0.000000,0.000000,0.000000}%
\pgfsetstrokecolor{textcolor}%
\pgfsetfillcolor{textcolor}%
\pgftext[x=0.464444in,y=0.102562in,left,base]{\color{textcolor}\rmfamily\fontsize{10.000000}{12.000000}\selectfont HGAT-Phase 1}%
\end{pgfscope}%
\begin{pgfscope}%
\pgfsetrectcap%
\pgfsetroundjoin%
\pgfsetlinewidth{1.259393pt}%
\definecolor{currentstroke}{rgb}{0.000000,0.549020,1.000000}%
\pgfsetstrokecolor{currentstroke}%
\pgfsetdash{}{0pt}%
\pgfpathmoveto{\pgfqpoint{1.667956in}{0.151173in}}%
\pgfpathlineto{\pgfqpoint{1.806845in}{0.151173in}}%
\pgfpathlineto{\pgfqpoint{1.945734in}{0.151173in}}%
\pgfusepath{stroke}%
\end{pgfscope}%
\begin{pgfscope}%
\definecolor{textcolor}{rgb}{0.000000,0.000000,0.000000}%
\pgfsetstrokecolor{textcolor}%
\pgfsetfillcolor{textcolor}%
\pgftext[x=2.056845in,y=0.102562in,left,base]{\color{textcolor}\rmfamily\fontsize{10.000000}{12.000000}\selectfont HGAT-Phase 1 + Phase 2}%
\end{pgfscope}%
\end{pgfpicture}%
\makeatother%
\endgroup%

%% file: Images/Ablation/HGAT_MEAN/combined_legend.pgf
%% Creator: Matplotlib, PGF backend
%%
%% To include the figure in your LaTeX document, write
%%   \input{<filename>.pgf}
%%
%% Make sure the required packages are loaded in your preamble
%%   \usepackage{pgf}
%%
%% Also ensure that all the required font packages are loaded; for instance,
%% the lmodern package is sometimes necessary when using math font.
%%   \usepackage{lmodern}
%%
%% Figures using additional raster images can only be included by \input if
%% they are in the same directory as the main LaTeX file. For loading figures
%% from other directories you can use the `import` package
%% and then include the figures with
%%   \import{<path to file>}{<filename>.pgf}
%%
%% Matplotlib used the following preamble
%%
\begingroup%
\makeatletter%
\begin{pgfpicture}%
\pgfpathrectangle{\pgfpointorigin}{\pgfqpoint{3.732133in}{0.275339in}}%
\pgfusepath{use as bounding box, clip}%
\begin{pgfscope}%
\pgfsetbuttcap%
\pgfsetmiterjoin%
\definecolor{currentfill}{rgb}{1.000000,1.000000,1.000000}%
\pgfsetfillcolor{currentfill}%
\pgfsetlinewidth{0.000000pt}%
\definecolor{currentstroke}{rgb}{1.000000,1.000000,1.000000}%
\pgfsetstrokecolor{currentstroke}%
\pgfsetdash{}{0pt}%
\pgfpathmoveto{\pgfqpoint{0.000000in}{0.000000in}}%
\pgfpathlineto{\pgfqpoint{3.732133in}{0.000000in}}%
\pgfpathlineto{\pgfqpoint{3.732133in}{0.275339in}}%
\pgfpathlineto{\pgfqpoint{0.000000in}{0.275339in}}%
\pgfpathlineto{\pgfqpoint{0.000000in}{0.000000in}}%
\pgfpathclose%
\pgfusepath{fill}%
\end{pgfscope}%
\begin{pgfscope}%
\pgfsetbuttcap%
\pgfsetmiterjoin%
\definecolor{currentfill}{rgb}{1.000000,1.000000,1.000000}%
\pgfsetfillcolor{currentfill}%
\pgfsetlinewidth{0.629696pt}%
\definecolor{currentstroke}{rgb}{0.000000,0.000000,0.000000}%
\pgfsetstrokecolor{currentstroke}%
\pgfsetdash{}{0pt}%
\pgfpathmoveto{\pgfqpoint{0.020000in}{0.020000in}}%
\pgfpathlineto{\pgfqpoint{3.712133in}{0.020000in}}%
\pgfpathlineto{\pgfqpoint{3.712133in}{0.255339in}}%
\pgfpathlineto{\pgfqpoint{0.020000in}{0.255339in}}%
\pgfpathlineto{\pgfqpoint{0.020000in}{0.020000in}}%
\pgfpathclose%
\pgfusepath{stroke,fill}%
\end{pgfscope}%
\begin{pgfscope}%
\pgfsetrectcap%
\pgfsetroundjoin%
\pgfsetlinewidth{1.259393pt}%
\definecolor{currentstroke}{rgb}{1.000000,0.160784,0.149020}%
\pgfsetstrokecolor{currentstroke}%
\pgfsetdash{}{0pt}%
\pgfpathmoveto{\pgfqpoint{0.075556in}{0.151173in}}%
\pgfpathlineto{\pgfqpoint{0.214444in}{0.151173in}}%
\pgfpathlineto{\pgfqpoint{0.353333in}{0.151173in}}%
\pgfusepath{stroke}%
\end{pgfscope}%
\begin{pgfscope}%
\definecolor{textcolor}{rgb}{0.000000,0.000000,0.000000}%
\pgfsetstrokecolor{textcolor}%
\pgfsetfillcolor{textcolor}%
\pgftext[x=0.464444in,y=0.102562in,left,base]{\color{textcolor}\rmfamily\fontsize{10.000000}{12.000000}\selectfont HGAT-Phase 1}%
\end{pgfscope}%
\begin{pgfscope}%
\pgfsetrectcap%
\pgfsetroundjoin%
\pgfsetlinewidth{1.259393pt}%
\definecolor{currentstroke}{rgb}{0.000000,0.549020,1.000000}%
\pgfsetstrokecolor{currentstroke}%
\pgfsetdash{}{0pt}%
\pgfpathmoveto{\pgfqpoint{1.667956in}{0.151173in}}%
\pgfpathlineto{\pgfqpoint{1.806845in}{0.151173in}}%
\pgfpathlineto{\pgfqpoint{1.945734in}{0.151173in}}%
\pgfusepath{stroke}%
\end{pgfscope}%
\begin{pgfscope}%
\definecolor{textcolor}{rgb}{0.000000,0.000000,0.000000}%
\pgfsetstrokecolor{textcolor}%
\pgfsetfillcolor{textcolor}%
\pgftext[x=2.056845in,y=0.102562in,left,base]{\color{textcolor}\rmfamily\fontsize{10.000000}{12.000000}\selectfont HGAT-Phase 1 + Phase 2}%
\end{pgfscope}%
\end{pgfpicture}%
\makeatother%
\endgroup%